\documentclass[11pt,a4paper]{article}
\usepackage[utf8]{inputenc}
\usepackage[T1]{fontenc}
\usepackage{amsmath, amssymb, amsthm}
\usepackage{hyperref}
\usepackage{booktabs}
\usepackage{graphicx}
\usepackage{multirow}
\usepackage{cleveref}
\usepackage{xcolor}
\usepackage{float}
\usepackage{colortbl}
\usepackage[a4paper,hmargin=2.5cm,vmargin=2.5cm,verbose]{geometry}
\graphicspath{{../figures/}{figures/}}

\definecolor{ndblue}{RGB}{30,90,180}
\definecolor{ndgreen}{RGB}{20,140,60}
\definecolor{ndred}{RGB}{190,30,30}
\definecolor{rowgray}{RGB}{245,245,245}

\newtheorem{theorem}{Theorem}
\newtheorem{definition}{Definition}

\newtheorem{remark}{Remark}

\newcommand{\V}{\mathcal{V}}
\newcommand{\E}{\mathcal{E}}

\title{A Universal Sweep-Ratio Ceiling for Activation Patching: \\ Cache-Replay Restoration and Circuit Discovery \\ in Persistent Computational Graphs}
\author{Abdallah Khemais \\ \textit{ISITCOM, University of Sousse}}
\date{August 2026}

\begin{document}
\maketitle

\begin{abstract}
Activation patching localizes which computations in a neural network cause its behaviour, but a
real study sweeps $K$ sites, and tape-based frameworks pay a full forward pass per site. On
NeuroDSL's persistent computational graph, a single patch already costs only its downstream
subgraph; we eliminate a second, avoidable cost -- restoring the corrupted baseline between sites
-- via cache replay instead of recomputation. Does patching become cheap enough with depth that an
exhaustive sweep scales into a fast alternative to approximate methods such as AtP*? We answer with
a theorem: the aggregate speedup of an exhaustive per-node sweep is sandwiched by exact bounds,
holding at every finite depth for every cost-by-depth profile, converging to exactly $2\times$
whenever no layer asymptotically dominates the network's cost -- strengthening a companion study's
depth-uniform-only result; when that fails, the bounds converge to an exactly computable $8/3$.
This ceiling rules out scale or architecture alone as a route to closing the ACDC/AtP* fidelity-cost
gap.

We confirm both halves empirically: cache-replay restoration cuts sweep cost by $36.1\%$ on an
8-layer CPU model, rising to $37$--$39\%$ at GPU scale (up to $\sim$1.82B parameters) once two
confounds are diagnosed and removed. Cross-validated against PyTorch on identical weights (parity
$1.23\times10^{-6}$), the single-patch advantage is a depth-dependent crossover matching the
theorem's prediction. Applied to a model trained on the induction task, the same search recovers
attention heads reaching $99.94\%$ of the causal effect. Finally, a grafted layer reaches lower
loss than an equal-budget control in a single run -- an observation, not a seeded claim, since a
three-seed test here shows such comparisons can invert sign -- while three pre-registered criteria
for causal-diagnosis-directed graft placement all fail.
\end{abstract}

\section{Introduction}
\label{sec:intro}

Mechanistic interpretability seeks to explain a neural network's behaviour by identifying which
internal computations are causally responsible for it. \textbf{Activation patching} (also called
causal tracing) \cite{rome,causalmediation} is the workhorse technique for this: run the model
once on a ``clean'' input and once on a ``corrupted'' input, then copy a single internal
activation from the clean run into the corrupted run and observe how much of the output moves
back towards the clean behaviour. The unit of a real study is not one patch but a \textbf{sweep}:
repeating this at every layer (and often every attention head or token position) to localize
where the causally relevant computation lives. Tooling such as TransformerLens
\cite{transformerlens} has made this sweep protocol standard, but in tape-based frameworks its
cost is $K$ full forward passes: PyTorch \cite{pytorch} and JAX \cite{jax} rebuild the
computational graph from nothing on every call, so patching one node costs exactly the same as
patching any other, regardless of how much computation actually lies downstream of it.

\textsc{NeuroDSL} \cite{neurodsl} maintains a persistent, mutable computational graph in which
every node tracks whether its cached value is still valid. Writing a node invalidates only its
true downstream dependents (its impact subgraph), and the next demand-driven evaluation
recomputes exactly that subgraph -- a mechanism proven to cost
$\mathcal{O}(|\mathcal{V}_{\theta}|)$, independent of total graph size \cite{neurodsl}. Activation
patching is mechanically the same operation (a node write followed by a demand), so a single patch
inherits this bound for free. A full sweep, however, is not just $K$ independent cheap patches:
each site must be tested from a common corrupted baseline, so the graph must be restored between
sites, and if restoration is done the same way a patch is applied it pays exactly the same
recomputation cost as the patch it is undoing -- eating back a substantial fraction of the saving
a single cheap patch promised. We show this is avoidable: the corrupted baseline was already
computed once, in full, before the first patch, so restoring to it requires no computation, only a
direct copy of values already sitting in a cache.

This raises a question sharper than an engineering optimization: if per-site cost genuinely shrinks
with depth, does an exhaustive, ACDC-style sweep -- testing every candidate site, the discipline
that makes ACDC \cite{acdc} exact where fast-but-approximate attribution methods such as AtP*
\cite{atpstar} are not -- become cheap enough \emph{in aggregate} to close this fidelity/cost gap?
We answer this with a theorem before describing any implementation, since the answer depends only
on the graph's structure, not on any particular code (\Cref{sec:ceiling}), and then confirm both
the theorem and the mechanism that realizes it empirically, from an 8-layer CPU model up to a
$1.82$-billion-parameter model on GPU, on random weights and on a model trained to solve a task
with a documented ground-truth circuit (\Cref{sec:results}).

\paragraph{Contributions.}
\begin{enumerate}
    \item \textbf{A universal sweep-ratio theorem.} The aggregate speedup of an \emph{exhaustive
    per-node} sweep is bounded by an exact pair-counting identity holding at every finite depth for
    \emph{every} cost-by-depth profile, with no asymptotic hypothesis, and these bounds converge to
    \emph{exactly} $2\times$ as depth grows whenever no single layer asymptotically dominates the
    network's cost (\Cref{thm:pernode}, \S\ref{sec:ceiling}) -- strictly strengthening a companion
    study's depth-uniform-only result \cite{costaccounting} -- together with a matching necessity
    remark showing that when this hypothesis fails, a single asymptotically dominating layer breaks
    the ceiling and the ratio converges instead to an exactly computable $8/3$ (\Cref{rem:atom}).
    \item \textbf{Amortized restoration.} The patching mechanism developed in \S\ref{sec:mechanism}
    restores a patched site's downstream cone by direct cache replay instead of recomputation -- a
    capability specific to a persistent graph, where every node is individually addressable with an
    explicit validity state, and one a framework that rebuilds its graph from scratch has no
    equivalent for.
    \item \textbf{Composable, searchable patching.} The same mechanism extends to simultaneous
    multi-site patches with cost bounded by the union of their cones, and to an automated greedy
    search built on top of it, correctly falling back to recomputation whenever a candidate's cone
    overlaps an already-selected site's (\S\ref{sec:composable}--\S\ref{sec:search}).
    \item \textbf{Correctness-first empirical validation} on an 8-layer CPU Transformer
    (\S\ref{sec:results}): five exact-equality invariants confirmed before any timing claim, a
    $36.1\%$ reduction in total sweep cost, and a structural-signal analysis showing downstream cone
    size predicts cost and causal importance across depths but carries no information among
    same-depth sibling sites.
    \item \textbf{Cross-framework and GPU-scale confirmation.} Weights exported to a PyTorch
    re-implementation confirm the theorem's per-site crossover at parity $1.23\times10^{-6}$
    (\S\ref{sec:p4}); at GPU scale (up to $\sim$1.82B parameters), diagnosing and removing two
    independent confounds -- a GPU clock state and an $\mathcal{O}(|\text{cone}|\times|\text{rules}|)$
    invalidation-bookkeeping cost -- reverses an initial shortfall into a gain of $37$--$39\%$,
    above the CPU figure, and retracts a roofline-style explanation offered for that shortfall
    (\S\ref{sec:gpuscale}).
    \item \textbf{Validated circuit discovery.} Trained on the induction task \cite{induction}, the
    unmodified search recovers a set of attention heads reaching $99.94\%$ of the causal effect;
    its first two heads are independently confirmed by attention patterns the search never
    examined, and a backward-pruning pass reduces the set to four layer-1 heads with no
    measurable loss (\S\ref{sec:induction}).
    \item \textbf{Structural surgery.} A structural-mutation primitive extends the same persistence
    to mutating structure: a layer grafted mid-training into a real trained model reaches a lower
    validation loss than an equal-budget fresh control, while three pre-registered criteria for
    letting causal diagnosis \emph{direct} a graft's placement all fail -- a clean negative result
    the cheap diagnose-graft-rediagnose cycle made testable in minutes (\S\ref{sec:surgery}).
\end{enumerate}

A companion paper exploits the same structural-mutation primitive for a third purpose beyond
patching and directed capacity placement -- growing a network's depth during training -- and is
reported separately, since it shares only the mechanism with this paper, not its method or
question.

All experiments use \textsc{NeuroDSL}'s existing, already-tested Llama-style transformer
implementation; no new model architecture was written for this paper. Code, tests, and
the executed notebooks reproducing every number reported here are available at
\url{https://github.com/nevermind78/NeuroDSL}.

\section{Related Work}
\label{sec:relatedwork}

\paragraph{Activation patching and circuit discovery.} Causal tracing \cite{rome} and causal
mediation analysis \cite{causalmediation} localize a behaviour by overwriting a single activation
and reading the resulting change; ACDC \cite{acdc} turns this into an exhaustive search over
candidate edges -- exact, but paying a full recomputation per site in a tape-based implementation.
Tooling such as TransformerLens \cite{transformerlens} makes the sweep protocol practical without
changing its asymptotic cost.

\paragraph{Approximate attribution.} AtP/AtP* \cite{atpstar} estimate every site's effect from a
single backward pass, trading exactness for a far larger constant-factor speedup than any locality
argument alone can offer, at the cost of well-characterized false-negative modes AtP* is explicitly
designed to bound. This paper does not compete with that line: \Cref{thm:pernode}
(\S\ref{sec:ceiling}) instead characterizes exactly where an exhaustive, exact mechanism like the
one here helps AtP*'s own recommended pipeline -- its exact-verification step over a ranked top-$k$
of deep, late candidates.

\paragraph{Persistent and reactive graph engines.} Unlike PyTorch \cite{pytorch} and JAX
\cite{jax}, which rebuild their computational graph from nothing on every call, \textsc{NeuroDSL}
\cite{neurodsl} keeps a persistent DAG whose invalidation is provably confined to a mutated node's
downstream cone \cite{surgery}. A companion cost-accounting study \cite{costaccounting} derives
the aggregate cost of a \emph{depth-stratified} sweep under this model, converging to
$(q{+}2)/(q{+}1)$ or $q{+}2$ in the Karamata index $q$ of the network's cost profile;
\Cref{sec:ceiling} strengthens this to a single, profile-independent constant under the sampling
protocol a real exhaustive sweep or automated search actually uses.

\paragraph{Greedy set search.} The greedy search of \S\ref{sec:search} superficially
resembles submodular maximization, where greedy addition carries a $1-1/e$ optimality guarantee
\cite{submodular}; \S\ref{sec:search} explains why that guarantee does not transfer here, since it
constrains the cost of combining sites, not the causal-recovery function actually being maximized.

\section{Background: Persistent Graphs and the Impact Subgraph}
\label{sec:background}

We rely directly on the persistent-graph model of \cite{neurodsl} and only restate what is
needed here. The graph stores named tensors and transformation rules that together define a
persistent DAG. Writing a new value to a node via \texttt{set!} triggers a downstream invalidation
traversal that clears the \texttt{valid} flag on the written node and on every node reachable from
it through the rule graph. A subsequent \texttt{demand!} call walks the (cached) topological order
and recomputes only the nodes it finds invalid, leaving everything else untouched.

\cite{neurodsl} introduces this engine and proves the analogous bound for the upstream
(parameter-update) traversal; the downstream case this paper relies on -- that the invalidation
routine visits exactly the \textbf{impact subgraph}
$\mathcal{G}_\theta = (\mathcal{V}_\theta, \mathcal{E}_\theta)$ of the written node $\theta$, the
set of nodes reachable from $\theta$ in the DAG, giving a recomputation cost of
$\mathcal{O}(|\mathcal{V}_\theta| + |\mathcal{E}_\theta|)$ independent of total graph size -- is
proved by exact double inclusion (soundness and completeness of the reachability traversal)
in \cite{surgery}. This bound was established and validated for \emph{parameter} updates during
training. Activation patching is, mechanically, also a node write followed by a demand -- so the
same bound applies directly to a patch, with no new theorem required, and it is this purely
structural fact -- cost depends on which nodes lie downstream, not on any tensor value -- that
\Cref{sec:ceiling} pushes to its aggregate limit before any mechanism or measurement is needed to
answer the question it asks.

\section{A Universal Ceiling on Exhaustive Sweep Cost}
\label{sec:ceiling}

Because a single patch's cost is a purely structural quantity (\Cref{sec:background}), a sharper
question can be asked before any mechanism is described or any number measured: if a search or a
systematic study patches \emph{every} candidate site of a network in turn, restoring a shared
corrupted baseline between sites, does the total cost of that exhaustive sweep converge to some
ceiling as the network grows deeper, and if so, to what? We answer this in full generality here;
\S\ref{sec:p4} and \S\ref{sec:results} confirm both the per-site and the aggregate answer
empirically, on real reactive graphs and against a real PyTorch implementation.

\begin{definition}[Depth-stratified sweep, recalled from \cite{costaccounting}]
\label{def:stratified}
A layered DAG of depth $L$ assigns to layer $j\in\{1,\dots,L\}$ a computational weight $w_j>0$
(its node count), with $N(L)=\sum_j w_j$, and a site's downstream cone coincides, up to an $O(1)$
per-site remainder that vanishes in the ratios below, with the suffix $\sum_{j>i}w_j$ of the layer
$i$ it belongs to. The depth-stratified sweep places $S$ candidate sites per layer, independent of
$w_j$, and its aggregate ratio is $\rho(L) = SL\cdot N(L)\,/\,S\sum_{i=1}^L\sum_{j>i}w_j$.
\end{definition}

\begin{theorem}[Aggregate sweep ratio, recalled from \cite{costaccounting}]
\label{thm:aggregate}
If $w_j \sim \ell(j)j^q$ for $\ell$ slowly varying and $q\ge0$ (Karamata), then $\rho(L) \to
(q+2)/(q+1)$ for this output-heavy profile, and $\to q+2$ for the reversed (input-heavy) profile
$w_j \sim \ell(L{+}1{-}j)(L{+}1{-}j)^q$; both recover $2$ at $q=0$. A wall-clock refinement of the
same result predicts a ceiling strictly below the combinatorial limit whenever per-site interpreter
overhead is a material fraction of per-node cost -- already non-binding, by direct measurement, at
transformer scale \cite{costaccounting}.
\end{theorem}

We take this statement, and its proof by Karamata's theorem for regularly varying sequences, as
given; it is not re-derived here. What it leaves open is whether the $q$-dependence -- and the
resulting anywhere-from-$1$-to-unbounded range of possible ceilings -- is a genuine structural
property of reactive invalidation, or an artifact of the one sampling protocol
\Cref{def:stratified} formalizes: one fixed representative site per layer, independent of the
layer's own size. The sweep this paper actually runs, and the sweep an automated circuit-discovery
search or a neuron-/edge-level ablation study runs in practice, tests \emph{every} individual
candidate site -- so a layer with more attention heads, or a wider MLP, is swept with
proportionally more sites, not with the same fixed count as a narrower layer. We show that under
this second, equally real protocol, the $q$-dependence vanishes entirely.

We reuse, without re-proving, the structural locality theorem of \cite{surgery} recalled in
\Cref{sec:background}: reactive invalidation seeded at a mutated node $s$ marks invalid exactly the
downstream cone $\V_s^{+} = \{v\in\V \mid \text{a path of length}\ge1\text{ from }s\text{ to }v\}$,
at cost $O(|\V_s^{+}|+|\E_s^{+}|)$.

\begin{definition}[Exhaustive per-node sweep]
\label{def:pernode}
In the layered cost model of \Cref{def:stratified}, assume the weights $w_j$ are integers and
layer $j$ consists of $w_j$ unit-cost nodes. The \emph{exhaustive per-node sweep} takes every node
as a candidate site, so layer $j$ hosts $w_j$ sites -- in contrast with the depth-uniform placement
of \Cref{def:stratified}. With $\V_v^{+}$ the downstream cone of node $v$ (every node of every
deeper layer, together with $v$'s descendants inside its own layer, up to the same vanishing
per-site remainder as above), write
\[
D(L) \;=\; \sum_{v} \big|\V_v^{+}\big|, \qquad
\rho_{\mathrm{node}}(L) \;=\; \frac{N(L)^2}{D(L)}
\]
for the ratio of $N(L)$ independent full recomputations to the cost of exhaustively patching every
node, each restored via the structural locality theorem's exact cone.
\end{definition}

\begin{theorem}[Universality of the exhaustive per-node ratio]
\label{thm:pernode}
Let $\|w\|_2^2 = \sum_{j=1}^{L} w_j^2$ and $N=N(L)$. For \emph{every} weight profile $(w_j)$:
\begin{enumerate}
\item[(i)] \emph{(Exact sandwich.)} $D(L)$ counts exactly the ordered comparable node pairs, and
\[
\frac{N^2 - \|w\|_2^2}{2} \;\le\; D(L) \;\le\; \binom{N}{2},
\qquad\text{hence}\qquad
\frac{2N}{N-1} \;\le\; \rho_{\mathrm{node}}(L) \;\le\; \frac{2}{\,1 - \|w\|_2^2/N^2\,},
\]
the left bound on $D$ (right bound on $\rho_{\mathrm{node}}$) attained iff every layer is an
antichain (no two nodes of the same layer comparable), and the right bound on $D$ iff every
layer is internally totally ordered -- in which case the comparability relation among nodes is a
single total order (as realized, e.g., by a fully sequential chain) and
$\rho_{\mathrm{node}}(L) = 2N/(N-1)$ exactly, at every finite $L$, for every profile, with no
asymptotic hypothesis whatsoever.
\item[(ii)] \emph{(Universal limit.)} If $\max_j w_j / N(L) \to 0$ -- no single layer carries an
asymptotically positive fraction of the total weight -- then $\rho_{\mathrm{node}}(L) \to 2$ for
every profile and either orientation. This hypothesis is strictly weaker than, and implied by,
\Cref{thm:aggregate}'s Karamata hypothesis: under either profile there,
$\|w\|_2^2/N^2 \sim (q+1)^2/\big((2q+1)L\big) \to 0$ for every $q \ge 0$.
\item[(iii)] \emph{(Rate.)} In the totally ordered case, $\rho_{\mathrm{node}} = 2 + 2/(N-1)$
exactly, i.e.\ $\Theta(1/N)$ -- which, under a Karamata profile, is $\Theta(1/L^{q+1})$ since
$N \sim Lw_L/(q+1)$, strictly faster than $1/L$ whenever $q>0$. In the layerwise-antichain case,
$\rho_{\mathrm{node}} = 2 + \tfrac{2(q+1)^2}{(2q+1)L}\,(1+o(1))$ under either Karamata profile of
\Cref{thm:aggregate}: here the rate is genuinely $\Theta(1/L)$, governed by depth alone, since
intra-layer width does not shrink the cone in this construction. The two cases coincide only at
$q=0$, where $N \sim L$.
\item[(iv)] \emph{(Orientation invariance.)} At every finite $L$, both bounds in (i) -- and
$\rho_{\mathrm{node}}$ itself in the antichain and totally ordered cases -- are invariant under
profile reversal $w_j \mapsto w_{L+1-j}$, unlike the asymmetric pair $(q+2)/(q+1)$ vs.\ $q+2$ of
\Cref{thm:aggregate}.
\end{enumerate}
\end{theorem}

\begin{proof}
$D(L)$ counts ordered pairs $(v,u)$ with $u \in \V_v^{+}$, i.e.\ comparable pairs. Decompose by
layers. \emph{Inter-layer}: every node of layer $i$ has every node of every layer $j>i$ in its
cone, contributing $\sum_{i<j} w_i w_j = \tfrac12(N^2 - \|w\|_2^2)$, by expanding
$N^2 = (\sum_j w_j)^2 = \|w\|_2^2 + 2\sum_{i<j} w_i w_j$. \emph{Intra-layer}: layer $i$ contributes
its own count $D_i$ of comparable ordered pairs, $0 \le D_i \le \binom{w_i}{2}$, extremes attained
by an antichain and a total order respectively. Summing,
\[
\frac{N^2-\|w\|_2^2}{2} \le D(L) \le \frac{N^2-\|w\|_2^2}{2} + \sum_i \frac{w_i(w_i-1)}{2}
= \frac{N^2-N}{2} = \binom{N}{2},
\]
proving (i); the per-site remainders of the layered cost model total $o(N^2)$ and vanish in the
ratio. For (ii), $\|w\|_2^2/N^2 \le (\max_j w_j/N)\cdot(\sum_j w_j/N) = \max_j w_j/N \to 0$ and
$N \ge L \to \infty$; both bounds of (i) converge to $2$, so $\rho_{\mathrm{node}} \to 2$ by
squeezing. Under a Karamata profile, $w_j^2$ is regularly varying of index $2q$, so Karamata's
theorem gives $\|w\|_2^2 \sim Lw_L^2/(2q+1)$, and with $N \sim Lw_L/(q+1)$ (as in
\Cref{thm:aggregate}'s proof) the ratio is $\sim (q+1)^2/((2q+1)L)$; the reversed profile leaves
$N$ and $\|w\|_2^2$ unchanged, both being symmetric functions of the multiset $\{w_j\}$.
(iii) follows from $2/(1-x) = 2+2x+O(x^2)$ at $x=\|w\|_2^2/N^2$, and from (i) in the totally
ordered case. (iv) is immediate: $N$ and $\|w\|_2^2$ are invariant under $j \mapsto L{+}1{-}j$, and
in the two extreme cases $\rho_{\mathrm{node}}$ is a function of these two quantities alone.
\end{proof}

\begin{remark}[Sampling design, not graph structure]
\label{rem:design}
\Cref{thm:aggregate} and \Cref{thm:pernode} are a matched pair: any aggregate ratio of this kind
equals $1/\mathbb{E}[U]$ for $U$ the downstream-weight fraction of a site drawn uniformly
\emph{among the sites}, and the two theorems differ only in the law this induces on depth.
Depth-uniform placement draws depth uniformly, and $\mathbb{E}[U]$ reads the cost profile
directly -- the $q$-dependent limits of \Cref{thm:aggregate}. Per-node placement draws depth
\emph{size-biased} by weight, and then, writing $p$ for the (continuum limit of the) normalized
weight density and $\bar P(t) = \int_t^1 p$ its survival function,
$\mathbb{E}[U] = \int_0^1 p(t)\bar P(t)\,dt = \tfrac12[\bar P(0)^2-\bar P(1)^2] = \tfrac12$
identically, for every density $p$; discretely, this continuum identity is nothing but the
pair-counting identity $\sum_{i<j}w_iw_j=(N^2-\|w\|_2^2)/2$ used in the proof above, an algebraic
fact that requires no regular variation and holds at every finite $L$. Neither regime is an
artifact of the other: standard activation-patching protocols that probe one representative site
per layer are the depth-stratified regime of \Cref{thm:aggregate}, while an automated
circuit-discovery search or a neuron-/edge-level ablation study that does not restrict itself to
one site per depth -- exactly what the sweep procedure and the greedy search run when their
candidate pool is every head or every neuron of every layer -- is the per-node regime of
\Cref{thm:pernode}. The universal constant $2$ is the
signature of size-biased (genuinely exhaustive) placement, approached from above at a rate
governed by depth ($\Theta(1/L)$) when layers have genuine width, or faster ($\Theta(1/N)$) on a
fully sequential chain (\Cref{thm:pernode}(iii)). A further, immediate corollary of the same closed
form: the ratio for a single site \emph{individually}, $N/|\V_v^+|$, grows without bound as its
relative depth approaches $1$ (the deepest sites), even though the sweep's aggregate stays pinned
near $2$ -- exactly the regime \Cref{sec:results} confirms both empirically (\S\ref{sec:p4}'s
PyTorch crossover) and in aggregate (\S\ref{sec:results}'s GPT-2-scale measurement).
\end{remark}

\begin{remark}[The no-macroscopic-layer hypothesis is necessary]
\label{rem:atom}
Hypothesis (ii) cannot be dropped when layers have genuine width: if a single antichain layer
carries $w_{j_0} = \lceil N/2 \rceil$ and the rest of the weight is spread thinly across the
remaining layers, $\|w\|_2^2/N^2 \to \tfrac14$ and $\rho_{\mathrm{node}}(L) \to 8/3 > 2$: the
sites of the heavy layer are mutually invisible (none lies in another's cone, being an
antichain), which deletes a positive fraction of the comparable pairs from $D(L)$. If instead the
heavy layer -- and every other layer -- is internally totally ordered, $\rho_{\mathrm{node}} =
2N/(N-1)$ regardless of the heavy layer's size, by part (i)'s exact identity: universality is
unconditional only up to intra-layer order, not layer size alone. \S\ref{sec:results} validates
this necessity directly, at zero numerical tolerance, on a real reactive graph built specifically
to violate hypothesis (ii).
\end{remark}

\section{Mechanism: Amortized Restoration}
\label{sec:mechanism}

The theorem above is a statement about graph structure alone; realizing its saving in practice
requires a mechanism, described here at the level of precision needed to state and check its
correctness and cost.

\subsection{Value Injection with Targeted Invalidation}
\label{sec:patchnode}

\texttt{set!} is designed to write leaf values -- inputs and parameters, nodes with no incoming
rule. Calling it on such a node clears the node's own \texttt{valid} flag, which is harmless
there, since \texttt{demand!} skips recomputing a node with no rule regardless of that flag.
Patching targets an \emph{internal} node instead -- one that already has a rule attached (e.g.\ a
transformer block's residual-stream output) -- for which clearing the node's own flag is not
harmless: the next \texttt{demand!} would recompute it from its rule, using its real (still
corrupted) inputs, and the injected value would be lost before it could be observed. The patch
primitive avoids this with no new graph-level mechanism, only a different composition of the
existing ones: it mutates the target node's value and validity state directly, so the node itself
is never recomputed, and invalidates only its true consumers by calling the same downstream
invalidation traversal (\Cref{sec:background}) on each of them individually, using the cached
consumers index of \S\ref{sec:consumersindex} rather than scanning every rule. One correctness
detail is load-bearing, not defensive style: the value written must be an explicit copy, not an
alias -- on a device where the cache value is already a resident array, aliasing the node's stored
value directly onto the cache's own buffer would let a later recomputation overwrite the cache
silently. This was caught empirically, not by inspection: a search's own trajectory reported real
recovery while an independent re-check of the identical patch set reported none, traced to exactly
this aliasing. Two further routines complete the single-patch interface: one copies every node's
value in a namespace into a plain dictionary (the copy is necessary since a live value is an alias
into the graph's own buffer), and a recovery metric computes the standard causal-tracing
normalization, $1 - \|\text{patched} - \text{clean}\| / \|\text{corrupted} - \text{clean}\|$.

\subsection{Restoration Without Recomputation}
\label{sec:sweep}

A sweep tests $K$ sites against the same corrupted baseline, so each site's test must end with the
graph restored to that baseline before the next site is tested. Restoring the same way a patch is
applied -- writing the corrupted value back and letting the graph re-invalidate and recompute --
pays exactly the same recomputation cost as the patch it undoes. But the corrupted run was
computed once, in full, before the first patch, and its entire state already sits in a captured
dictionary of node values: restoring a patched site's downstream cone to that baseline is
therefore not a computation to redo, but a lookup already answered. The cache-replay restoration
primitive writes the cached values directly into each node of the cone and marks it valid,
executing no rule; a read-only helper computes that cone with exactly the traversal the
invalidation routine would use, so the set of nodes restored is, by construction, identical to the
set a patch would have invalidated -- the fact that makes the correctness argument of
\S\ref{sec:correctness} an equality, not an approximation. This capability is specific to a
persistent graph: a framework that rebuilds its computation from scratch on every call has no
individually addressable node to write a cached value into, and no primitive corresponding to
``restore this, without recomputing it.'' The sweep procedure orchestrates the full loop -- patch,
measure, restore -- for a list of sites, changing only the restoration step relative to a naive
implementation; the measurement step, the actual scientific quantity of interest, is untouched.

\subsection{Composable Multi-Site Patching}
\label{sec:composable}

Path patching and its variants need to patch several nodes at once and observe their joint effect.
The invalidation mechanism underlying the patch primitive never assumed a single node changes at a
time: patching several nodes and calling \texttt{demand!} once already computes the union of their
downstream cones correctly, with any shared descendant recomputed only once. A multi-site patch
routine exposes this with no new graph-level primitive, simply applying the single-site patch to
each site in turn before the shared \texttt{demand!} call. For two sites where neither is reachable
from the other (e.g.\ two attention heads merged only downstream by a later concatenation),
applying them in either order gives identical results, since neither patch's invalidation can
reach the other's node -- the commuting case \S\ref{sec:results} evaluates. For two sites in an
ancestor-descendant relationship, the multi-site patch applies patches in list order, with the
last write to a shared location winning -- the same well-defined semantics as any sequential
in-place update.

\subsection{Automated Search and Its Limits}
\label{sec:search}

A combined patch of $m$ sites costs at most the sum of their individual costs, and typically less
when their cones overlap -- a coverage function, the canonical example of a submodular set
function. This makes it practical to search over combinations rather than rely solely on
independent single-site attributions: the greedy search procedure iteratively adds, from a
candidate pool, whichever remaining site most increases joint recovery, stopping once no candidate
improves on the current best. It is tempting to read the submodularity of the cost side as
licensing the classical $1-1/e$ greedy guarantee for submodular maximization \cite{submodular}, but
that guarantee applies to the function being \emph{maximized} -- here, recovery, not cost -- and
nothing in this paper establishes that recovery is submodular in the set of patched sites (it is a
property of the network's nonlinear response, not a counting function over reachable nodes;
\S\ref{sec:results} shows it is not even additive). The search is therefore an adaptive heuristic
with no proven approximation guarantee, validated empirically instead (by independent
recomputation, Invariant 5 of \S\ref{sec:correctness}), despite superficially resembling a setting
where a guarantee would exist.

Each step of the search tests a candidate \emph{on top of} whatever sites are already selected and
still active -- different from every use of cache-replay restoration in \S\ref{sec:sweep}, which
always restores from the fully corrupted baseline. If the candidate's cone overlaps a selected
site's cone (unavoidable once two sites share a downstream merge point, \S\ref{sec:composable}),
restoring the candidate from the corrupted cache would also reset the shared region to its
\emph{fully} corrupted value, silently discarding the selected site's still-active contribution.
This is not a defect in cache-replay restoration -- its guarantee was always specific to undoing
one patch from a fully corrupted baseline, and continues to hold exactly there -- but it means a
different procedure is needed while a search is in progress. An adaptive-restoration step applies
cache-based restoration only where that guarantee holds -- comparing the candidate's cone against
the union of already-selected cones, a set computation requiring no graph evaluation -- and falls
back to recomputation-based restoration, which remains correct regardless of overlap, everywhere
else.

\section{Experimental Setup}
\label{sec:setup}

Unless stated otherwise, we use \textsc{NeuroDSL}'s existing, already-tested Llama-style transformer
implementation (8 layers, hidden dimension 128, 8 attention heads, sequence length 16) -- no new
architecture was written for this paper. The model is fed a random $(16, 128)$ matrix
directly as its input node, with no token or positional embeddings and no output head, since
demonstrating the systems capability requires no language-modelling semantics.

\paragraph{Corruption protocol.} We generate a clean input, then corrupt it by replacing a single
token's row (position~1) with fresh noise -- the standard single-token causal-tracing protocol.

\paragraph{Patch granularity.} Cost is measured by patching each layer's entire output tensor,
since cost does not depend on which positions are patched, only on how much computation lies
downstream. Recovery is measured by patching only the corrupted token's row: replacing a layer's
entire output with its clean counterpart makes every subsequent computation identical to the clean
run by determinism, which gives no depth-dependent signal, whereas patching only the affected
position reveals where its influence is reintegrated into the network.

\section{Experimental Results}
\label{sec:results}

Every result below is tied to a specific claim made above: exactness of the mechanism
(\S\ref{sec:correctness}), the cone-based cost model of \Cref{sec:background}
(\S\ref{sec:costdepth}), the restoration saving of \S\ref{sec:sweep} (\S\ref{sec:sweepresults}),
the search of \S\ref{sec:search} (\S\ref{sec:sweepresults}), the per-site crossover and aggregate
ceiling of \Cref{thm:pernode} (\S\ref{sec:p4}--\S\ref{sec:ceilingexp}), the mechanism's behaviour
at production scale (\S\ref{sec:gpuscale}), and whether the search finds anything real
(\S\ref{sec:induction}), before finally extending it beyond patching to structural mutation
(\S\ref{sec:surgery}).

\subsection{Correctness Invariants}
\label{sec:correctness}

Following the same discipline as \cite{neurodsl} -- correctness before any speed claim -- every
mechanism above is validated by an invariant that does not depend on comparing two implementations
that could share the same flaw, all confirmed before any timing measurement was taken.

\begin{itemize}
    \item \textbf{Invariant 1 (survival).} A node's value immediately after a single-site patch
    equals the same value after a subsequent \texttt{demand!} call on the output. Maximum absolute
    difference: $\mathbf{0.0}$ (exact).
    \item \textbf{Invariant 2 (last-layer identity).} In our test model the output node \emph{is}
    the last block's residual-stream output, so patching one is structurally patching the other:
    recovery must equal exactly $1.0$. Measured: $\mathbf{1.000000}$.
    \item \textbf{Invariant 3 (restoration equivalence).} For the same site, patched from the same
    corrupted baseline, the full graph state after cache-replay restoration matches the state after
    a patch followed by \texttt{demand!} exactly, node for node -- the invariant that licenses
    \S\ref{sec:sweepresults}: any wall-clock difference between the two paths is pure overhead
    removed, not a shortcut that changes what is measured.
    \item \textbf{Invariant 4 (commutativity).} For two sibling attention heads
    (\S\ref{sec:composable}), the output after a joint two-site patch matches the output after the
    same two patches applied in reverse order exactly.
    \item \textbf{Invariant 5 (search reproducibility).} After the greedy search returns, patching
    all selected sites at once on a graph freshly reset to the corrupted baseline -- a code path
    entirely separate from the search's internal bookkeeping -- reproduces the search's own final
    recovery exactly.
\end{itemize}

\subsection{Cost and Recovery vs.\ Depth}
\label{sec:costdepth}

\Cref{tab:results} reports, for each layer, its downstream cone size $|\mathcal{V}_\theta|$
(computed read-only before patching), the wall-clock cost of patching that layer and recomputing
the output (trimmed mean over 15 alternated runs, controlling for CPU clock variance as in
\cite{neurodsl}), and the recovery achieved by patching only the corrupted token's position. The
reference full-forward cost is $6.201 \pm 0.302$~ms, measured with the same rigor.

\begin{table}[H]
\centering
\caption{Patch cost, downstream cone size, and recovery vs.\ layer depth, 8-layer Llama-style
model (dim=128).}
\label{tab:results}
\begin{tabular}{c c c c c}
\toprule
\textbf{Layer} & \textbf{Cone size} & \textbf{Cost (ms)} & \textbf{Cost (\% of full forward)} & \textbf{Recovery} \\
\midrule
1 & 484 & 5.418 & 87.4\% & 0.753 \\
2 & 415 & 4.606 & 74.3\% & 0.666 \\
3 & 346 & 3.831 & 61.8\% & 0.613 \\
\rowcolor{rowgray}
4 & 277 & 3.071 & 49.5\% & 0.565 \\
5 & 208 & 2.191 & 35.3\% & 0.521 \\
6 & 139 & 1.444 & 23.3\% & 0.461 \\
7 & 70  & 0.734 & 11.8\% & 0.435 \\
8 & 1   & 0.000 & 0.0\%  & 0.386 \\
\bottomrule
\end{tabular}
\end{table}

\begin{figure}[H]
\centering
\includegraphics[width=0.49\textwidth]{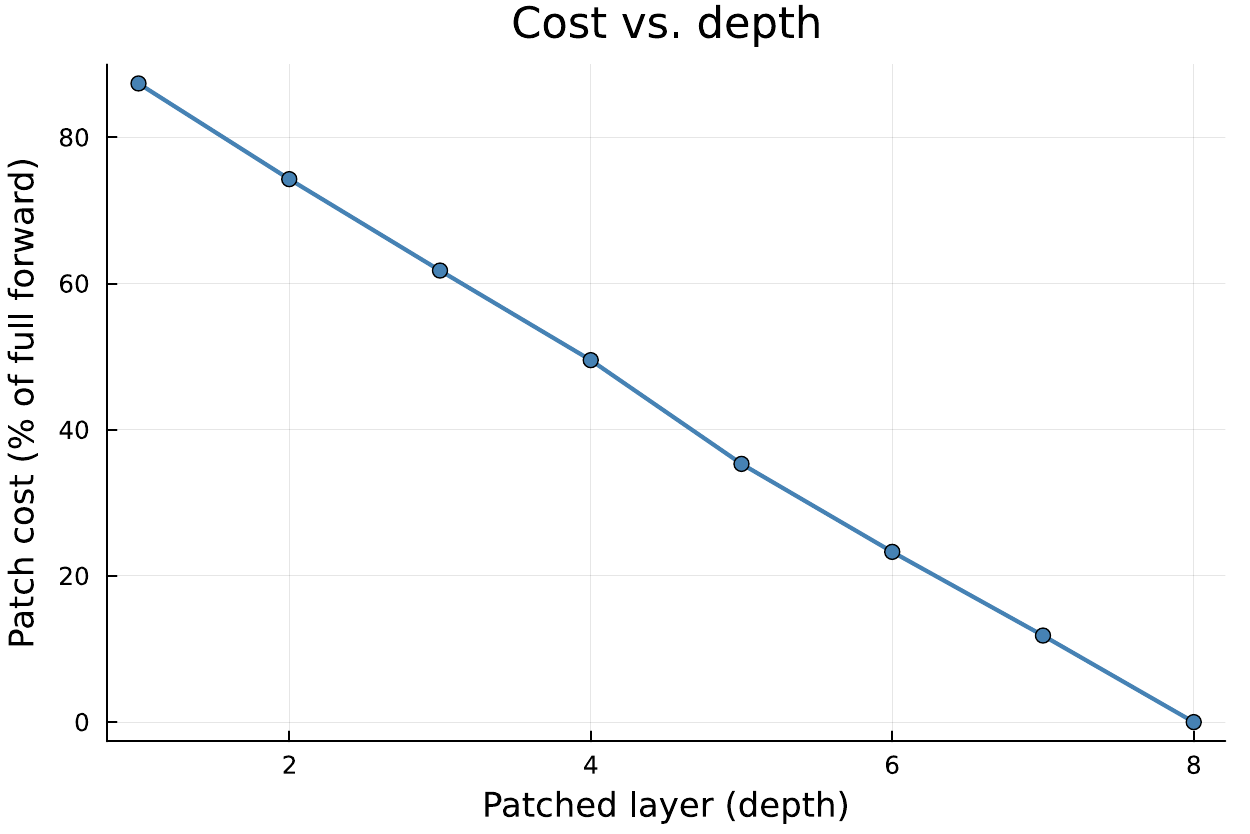}
\includegraphics[width=0.49\textwidth]{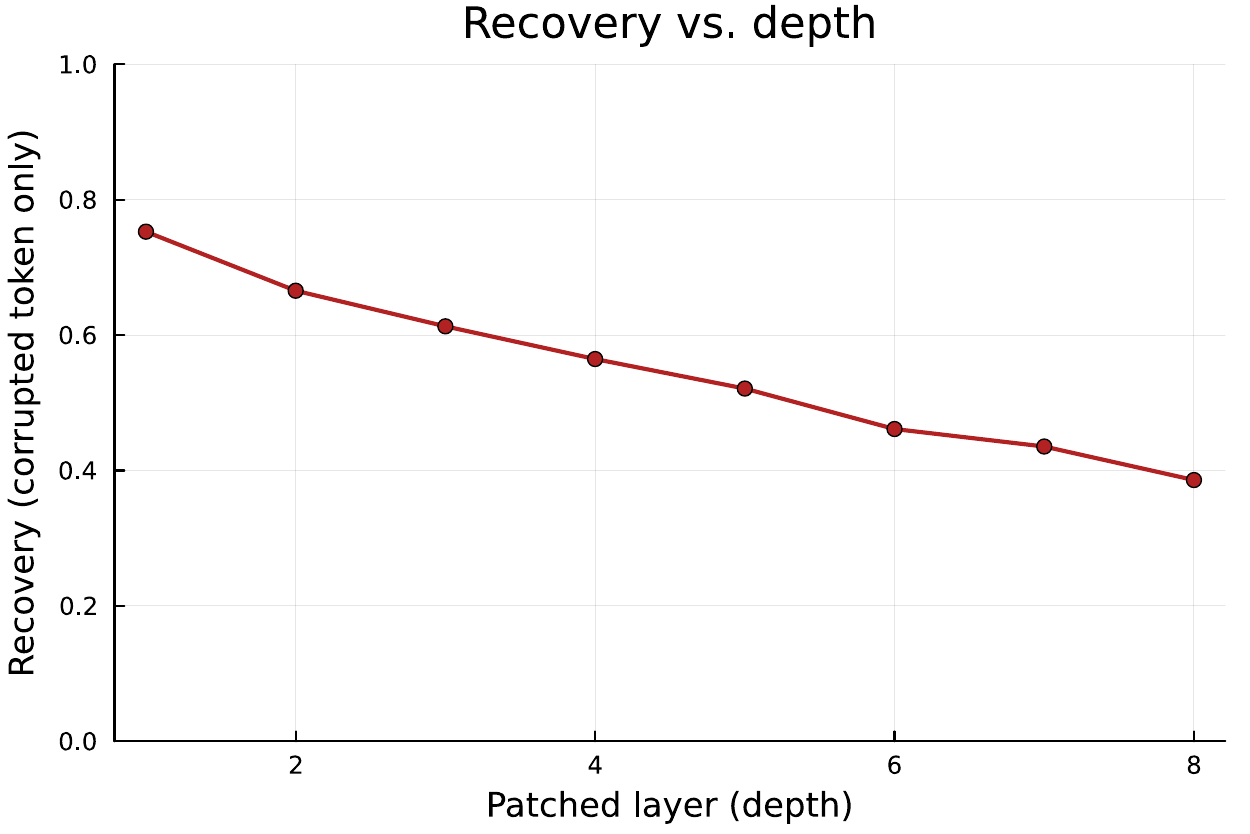}
\caption{Left: patch cost as a percentage of a full forward pass, by layer depth. Right:
recovery of the corrupted token's position, by layer depth. Both decrease monotonically with
depth; cost reaches exactly zero at the output layer, where nothing remains downstream to
recompute.}
\label{fig:results}
\end{figure}

Cost decreases monotonically with depth, reaching exactly $0.0\%$ at the output layer, where the
impact subgraph is empty by definition -- directly confirming \Cref{sec:background}'s cone-based
cost model. \paragraph{A cross-check on measurement rigor.} The cost column above is cumulative
(patching layer $i$ recomputes the entire downstream suffix), so it has no reason to sum to any
particular total; the \emph{marginal} cost of layer $i$ is instead the disjoint contribution
specific to that layer alone, $\text{marginal}(i) = \text{cumulative}(i{-}1) -
\text{cumulative}(i)$. By the discrete analogue of the fundamental theorem of calculus, summing the
marginal costs back up must telescope to exactly the full-forward cost, for any monotone nested
cost sequence. \Cref{tab:marginal} reports this decomposition as an independent cross-check.

\begin{table}[H]
\centering
\caption{Marginal cost per layer -- disjoint contributions that sum to the full-forward cost.}
\label{tab:marginal}
\begin{tabular}{c c c}
\toprule
\textbf{Layer} & \textbf{Marginal cost (ms)} & \textbf{Marginal cost (\% of full forward)} \\
\midrule
1 & 0.783 & 12.6\% \\
2 & 0.812 & 13.1\% \\
\rowcolor{rowgray}
3 & 0.775 & 12.5\% \\
4 & 0.760 & 12.3\% \\
5 & 0.880 & 14.2\% \\
\rowcolor{rowgray}
6 & 0.746 & 12.0\% \\
7 & 0.710 & 11.4\% \\
8 & 0.734 & 11.8\% \\
\midrule
\textbf{Sum} & \textbf{6.200} & \textbf{100.0\%} \\
\bottomrule
\end{tabular}
\end{table}

The sum matches the independently-measured full-forward cost ($6.201$~ms) to within $0.001$~ms,
consistent with the two quantities being the same underlying cost decomposed two different ways.

\subsection{Amortized Sweep, Composition, and Search}
\label{sec:sweepresults}

\Cref{tab:sweep} compares the total cost of a full 8-site sweep under the two restoration
strategies of \S\ref{sec:sweep} (trimmed mean over 10 alternated runs).

\begin{table}[H]
\centering
\caption{Total cost of an 8-site sweep, by restoration strategy.}
\label{tab:sweep}
\begin{tabular}{l c}
\toprule
\textbf{Restoration strategy} & \textbf{Total sweep cost (ms)} \\
\midrule
Recomputation (patch, then re-evaluate) & 52.79 $\pm$ 1.49 \\
\rowcolor{rowgray}
Cache replay (direct restoration, no recomputation) & \textbf{33.72 $\pm$ 2.24} \\
\bottomrule
\end{tabular}
\end{table}

\begin{figure}[H]
\centering
\includegraphics[width=0.6\textwidth]{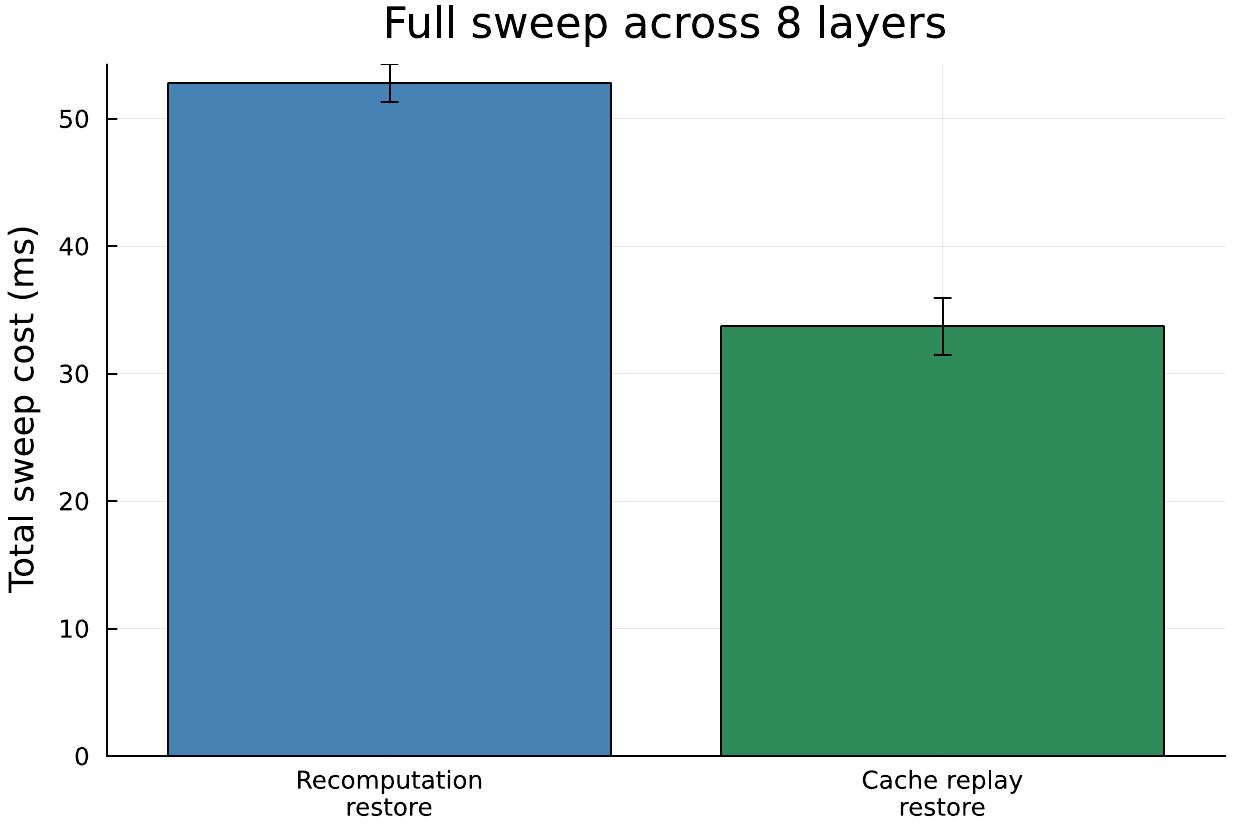}
\caption{Total cost of a full 8-site sweep, recomputation-based vs.\ cache-replay restoration.}
\label{fig:sweep}
\end{figure}

Cache-replay restoration reduces total sweep cost by \textbf{36.1\%}, verified by Invariant 3 to
leave the graph in an identical state either way -- confirming \S\ref{sec:sweep}'s claim directly,
additively on top of the per-patch savings of \Cref{tab:results}.

\paragraph{Composable patching.} We patch two sibling attention heads (heads 2 and 3 of layer 1),
individually and jointly. \Cref{tab:composable} shows the joint recovery ($0.0647$) below the
additive sum of the individual recoveries ($0.0723$), confirming the multi-site patch computes the
network's actual (nonlinear) joint response rather than a superposition of independent effects.
The two heads' cones overlap
almost entirely ($493$ nodes each, union $494$): patching both at once costs essentially half of
treating them as unrelated single-site patches.

\begin{table}[H]
\centering
\caption{Individual vs.\ joint recovery for two sibling attention heads.}
\label{tab:composable}
\begin{tabular}{l c}
\toprule
\textbf{Patch} & \textbf{Recovery} \\
\midrule
Head 2 alone & 0.0295 \\
Head 3 alone & 0.0427 \\
Additive sum (head 2 + head 3) & 0.0723 \\
\rowcolor{rowgray}
Both heads, jointly & \textbf{0.0647} \\
\bottomrule
\end{tabular}
\end{table}

\paragraph{Automated search.} \Cref{tab:greedy} reports the greedy search's trajectory over the 8
attention heads of a single layer: it stops after 4, none of the remaining heads improving on a
cumulative recovery of $0.0977$. Recomputing this combination independently as a fresh joint patch
on a graph reset to the corrupted baseline gives an identical $0.0977$ (Invariant 5) -- the
adaptive restoration of \S\ref{sec:search}, including its overlap-triggered fallbacks, never
desynchronized the graph from an independent recomputation.

\begin{table}[H]
\centering
\caption{Greedy search trajectory over 8 candidate attention heads (one layer).}
\label{tab:greedy}
\begin{tabular}{c l c}
\toprule
\textbf{Step} & \textbf{Site added} & \textbf{Cumulative recovery} \\
\midrule
1 & Head 3 & 0.0427 \\
\rowcolor{rowgray}
2 & Head 5 & 0.0682 \\
3 & Head 2 & 0.0864 \\
\rowcolor{rowgray}
4 & Head 8 & 0.0977 \\
\bottomrule
\end{tabular}
\end{table}

\subsection{Structural Signal: Cone Size vs.\ Causal Importance}
\label{sec:structuralsignal}

Since \Cref{tab:results} already reports each layer's cone size alongside cost and recovery, a
natural question is whether cone size -- computable without ever running a patched forward pass --
signals causal importance, or only recomputation cost. Across the 8 layers, cone size correlates
almost perfectly with cost ($r=0.9997$, expected: both count the same recomputed node set) and
closely with recovery ($r=0.9928$) -- but this second correlation is confounded, since cost and
recovery both track depth. Holding depth fixed is more informative: \Cref{tab:heads} repeats the
corrupted-token-only recovery protocol on each of layer 1's 8 attention heads individually. Because
all 8 heads merge into the same downstream chain, their cones are not merely similar but
\emph{identical} ($493$ nodes each); their individual recoveries, in contrast, vary meaningfully
and even in sign ($-0.0082$ to $+0.0237$).

\begin{table}[H]
\centering
\caption{Downstream cone size and individual recovery for 8 sibling attention heads (layer 1,
depth held fixed).}
\label{tab:heads}
\begin{tabular}{c c c}
\toprule
\textbf{Head} & \textbf{Cone size} & \textbf{Recovery} \\
\midrule
1 & 493 & $-0.0071$ \\
2 & 493 & $+0.0200$ \\
\rowcolor{rowgray}
3 & 493 & $+0.0237$ \\
4 & 493 & $-0.0082$ \\
5 & 493 & $+0.0198$ \\
\rowcolor{rowgray}
6 & 493 & $-0.0029$ \\
7 & 493 & $+0.0019$ \\
8 & 493 & $+0.0108$ \\
\bottomrule
\end{tabular}
\end{table}

\begin{figure}[H]
\centering
\includegraphics[width=0.9\textwidth]{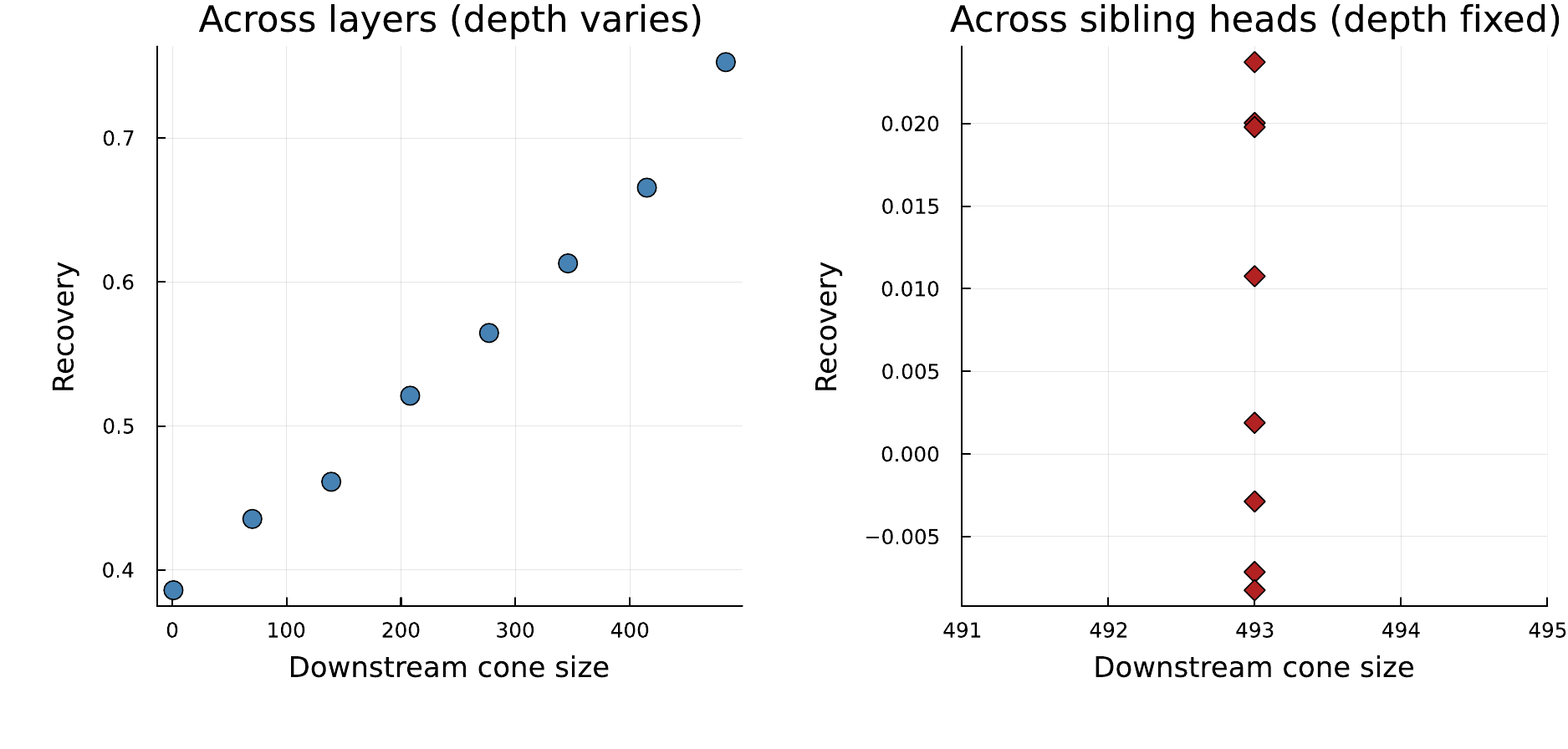}
\caption{Downstream cone size vs.\ recovery. Left: across the 8 layers, where depth drives both
quantities together. Right: across the 8 sibling heads, where cone size is constant but recovery
still varies.}
\label{fig:structural}
\end{figure}

Cone size is therefore a reliable proxy for recomputation cost at any depth, and tracks the trend
of causal importance across depths, but among sites sharing a depth it carries no information --
distinguishing which one matters still requires the direct measurement this paper's mechanism
makes cheap.

\begin{figure}[H]
\centering
\includegraphics[width=0.8\textwidth]{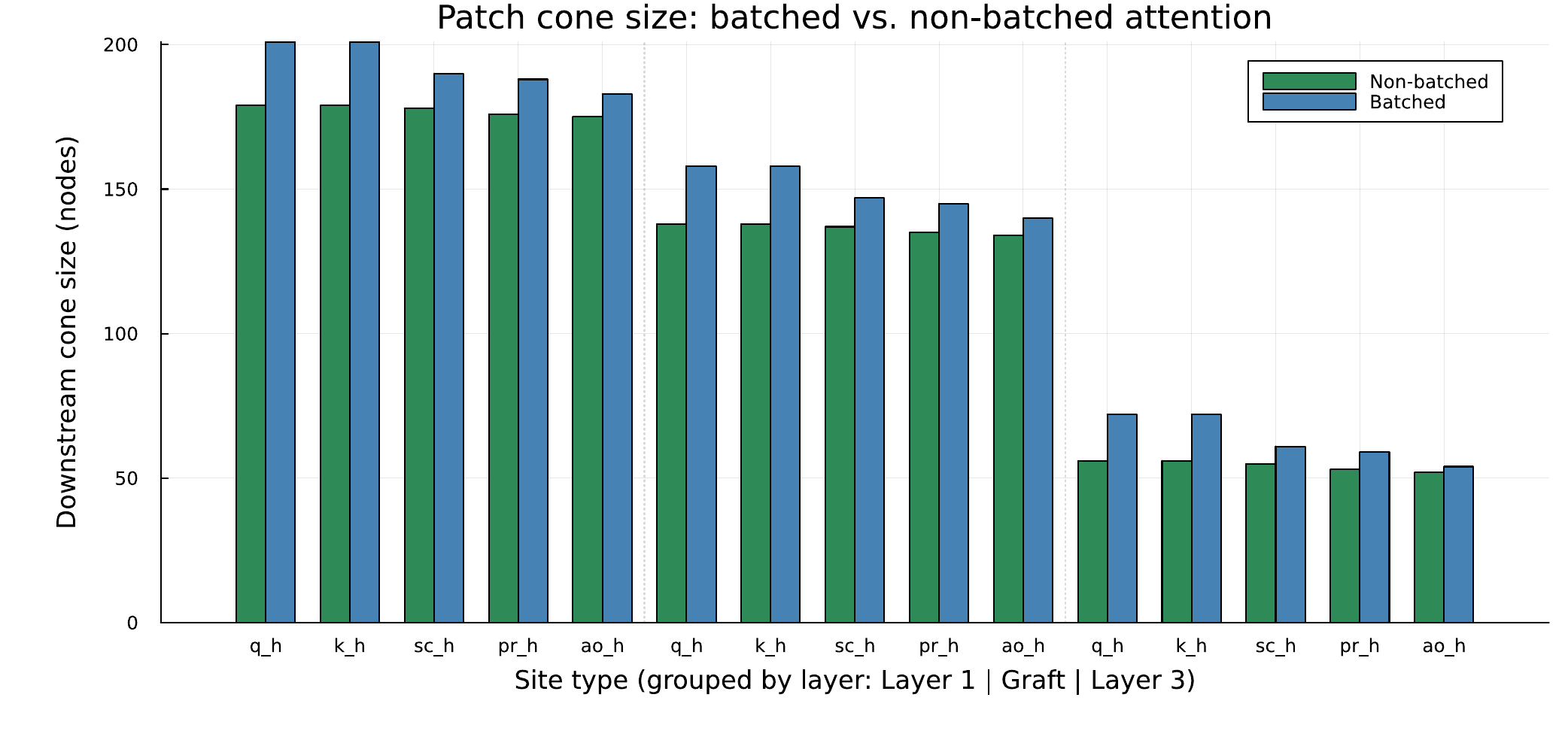}
\caption{Downstream cone size, batched vs.\ non-batched attention, three depths. Query/key sites
cost far more under batching ($4n{-}2$) than post-softmax or output sites ($n$ or $0$).}
\label{fig:p1bis}
\end{figure}

\paragraph{A structural caveat under batched attention.} \textsc{NeuroDSL} also offers an opt-in
batched multi-head attention path (off by default everywhere else in this paper), fusing all
heads' projections into two shared tensors per layer for throughput. This
complicates cone size exactly where \Cref{tab:heads} found it uninformative: patching a query or
key site under batching pulls in every sibling head's downstream chain (a cone excess of $4n-2$
for $n$ heads), against an excess of only $n$ past the first fusion point and $0$ for the
post-softmax-value output site. Both terms were derived from the graph construction and verified
against measurement afterward, matching exactly on all three tested depths (\Cref{fig:p1bis}) -- a
real, precisely characterized cost that opt-in batching trades against its throughput gain, not a
caveat affecting any other measurement in this paper.

\subsection{Cross-Framework Validation Against PyTorch}
\label{sec:p4}

Everything above confirms cost and correctness on \textsc{NeuroDSL} alone; we now benchmark
against a real PyTorch run on identical weights, to confirm the per-site crossover
\Cref{rem:design} predicts. Weights from a 5-effective-layer Llama-style model (4 original layers
plus one inserted mid-training by the structural-mutation primitive, \S\ref{sec:surgery}) are
exported through \textsc{NeuroDSL}'s existing serialization into a PyTorch re-implementation of the
same architecture. Parity is verified before any timing claim: forward-pass output matches to a
maximum absolute difference of $1.23\times10^{-6}$. Three methods are then compared across 20
attention-head sites (5 layers $\times$ 4 heads): the sweep procedure, unmodified; a naive PyTorch
hook recomputing a full forward pass per site; and a hand-optimized PyTorch variant resuming from a
cached input to the patched layer but still recomputing an entire layer's attention to patch one
head.

\begin{figure}[H]
\centering
\includegraphics[width=0.85\textwidth]{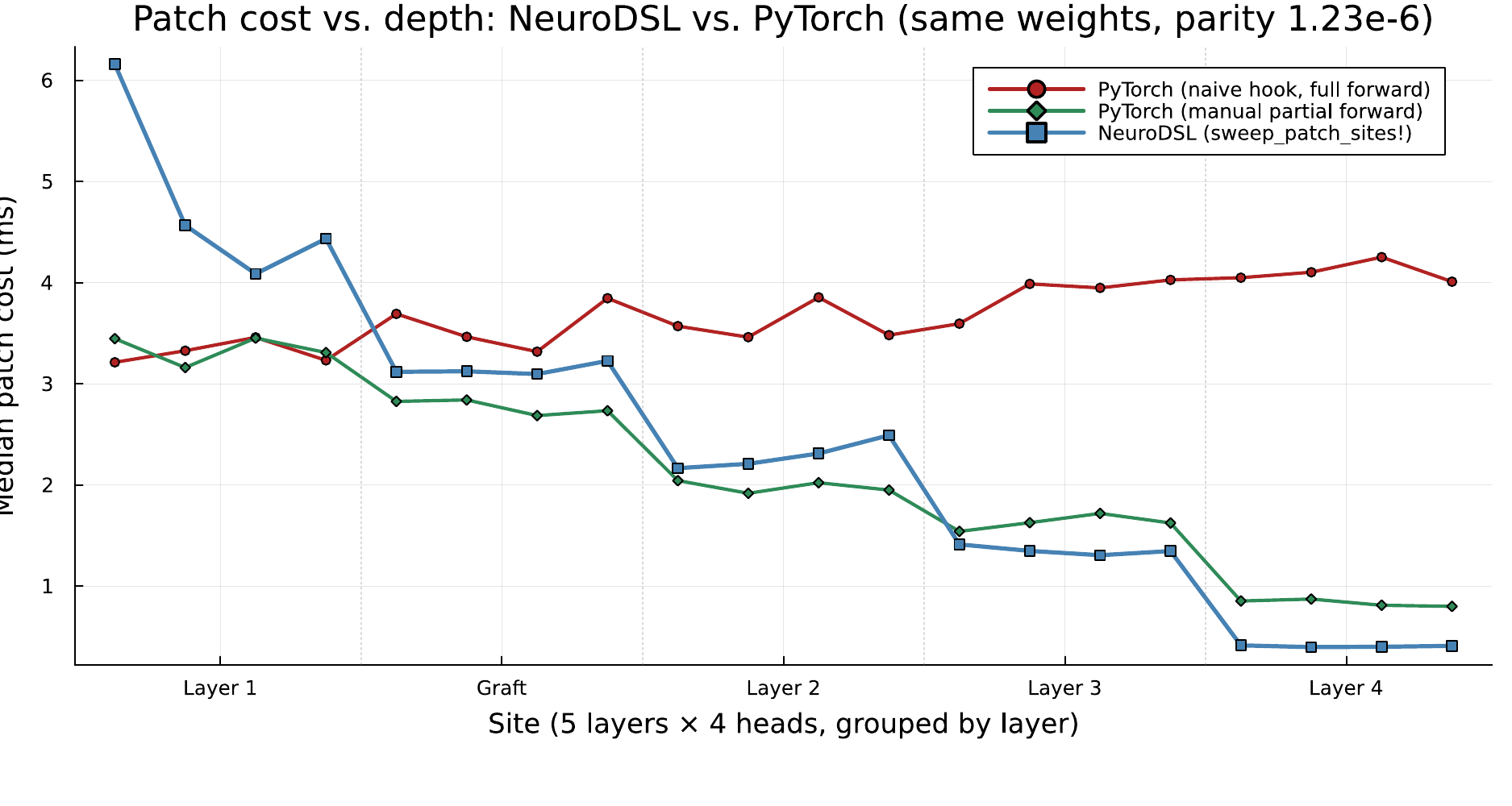}
\caption{Patch cost vs.\ depth, identical weights (parity $1.23\times10^{-6}$), three methods.
\textsc{NeuroDSL} trails both PyTorch variants at the shallowest site, where the downstream cone
is close to the entire remaining graph, and leads the naive hook by up to $10\times$ at the
deepest.}
\label{fig:p4}
\end{figure}

The naive hook's cost is flat across depth, exactly as the structural argument predicts.
\textsc{NeuroDSL} is \emph{slower} at the shallowest site, where there is little for it to skip and
the constant overhead of many individually-addressable kernel launches costs more than it saves;
it overtakes the hand-optimized variant by the third layer and reaches up to $10\times$ the naive
hook's cost at the deepest site. This is exactly \Cref{rem:design}'s individual-ratio remark
confirmed on real hardware: the advantage is a crossover, not a uniform speedup -- a full forward
pass costs $6.34$~ms on \textsc{NeuroDSL} versus $3.26$~ms on PyTorch, the same $\sim\!2\times$ gap
the shallowest-site comparison reflects, consistent with \textsc{NeuroDSL} not aiming to
out-compute cuBLAS on raw FLOPs.

\subsection{Confirming the Universal Ceiling}
\label{sec:ceilingexp}

\Cref{sec:p4} confirms a single patch's advantage grows with depth. Since \Cref{thm:pernode} is a
statement about the \emph{aggregate} cost of testing every site, its confirmation needs no trained
model or task, only graph structure: on a Llama-style model with $12$ layers, $12$ heads,
$\text{dim}=768$ (GPT-2-small's shape), batched attention, random weights, we exhaustively sweep
the $156$ sites ACDC-style coverage would test ($144$ attention-head outputs, $12$ MLP outputs).
The aggregate ratio -- naive-hook cost divided by the sweep procedure's actual cost -- is
$2.12\times$. At roughly double the scale ($24$ layers, $16$ heads, $\text{dim}=1024$, $408$
sites), the ratio is $2.10\times$: essentially unchanged, not the movement toward $3\times$ the
depth-dependent crossover of \Cref{sec:p4} alone might suggest. Both configurations are
depth-uniform, the simplest instance of \Cref{thm:pernode}; the exact closed-form cone-size formula
reproducing all $564$ measured cone sizes with zero residual, and the corresponding $\beta=0$
predictions ($2.145$, $2.073$) the two measured ratios sit within $1.3\%$ of, are established in
full in the companion cost-accounting study \cite{costaccounting} and not re-derived here.

\paragraph{Zero-tolerance validation on non-uniform profiles.} Both GPT-2-scale architectures above
are depth-uniform by construction, so they cannot alone distinguish \Cref{thm:pernode} from
\Cref{thm:aggregate}. We validate \Cref{thm:pernode} directly, at zero numerical tolerance, using
the downstream-cone helper on graphs built specifically with non-uniform per-layer weight. On a
fully sequential chain ($N \approx 4000$ nodes, three Karamata profiles, $L \in \{20,80,320\}$),
treating every node as a site gives $D(L) = \binom{N}{2}$ \emph{exactly} in every configuration,
hence $\rho_{\mathrm{node}} = 2N/(N-1) \approx 2.0005$ throughout, independent of $L$ at fixed
$N$ -- confirming the $\Theta(1/N)$ rate of \Cref{thm:pernode}(iii), where \Cref{thm:aggregate}
would instead predict, on the very same graphs, values ranging from $1.5$ to $4.0$. On layered
graphs with genuine per-layer weighting ($w_j \propto j^q$ or $(L{-}j{+}1)^q$, $L \in
\{20,\dots,320\}$, $q \in \{0,0.5,1,2\}$), the identity $2\sum_i w_i T_i = N^2 - \|w\|_2^2$ holds
exactly at every configuration tested, $\rho_{\mathrm{node}}(L)$ converges to $2$ from above at
the predicted rate (e.g.\ $q=2$: predicted $1.8$, measured $1.778$ at $L=320$)
\emph{identically} under both orientations -- direct confirmation of \Cref{thm:pernode}(iv),
in sharp contrast to \Cref{thm:aggregate}'s asymmetric limits on the same profiles. Finally, a
layered graph built to violate hypothesis (ii) directly -- one artificially macroscopic layer
holding half the total node count -- gives $\rho_{\mathrm{node}}(L) \to 8/3 \approx 2.667$, not
$2$ (measured $2.7701$ at $L=10$, decreasing monotonically to $2.6892$ at $L=80$): \Cref{rem:atom}
confirmed on a real graph, not merely as an algebraic possibility.

\paragraph{What the GPT-2-scale measurement rests on.} The two measured ratios ($2.1205$,
$2.1009$) sit close to, and are consistent with converging toward, $2$ from above, exactly as both
\Cref{thm:aggregate} (at its $q=0$ instance) and \Cref{thm:pernode} (unconditionally, since
hypothesis (ii) holds trivially when every layer carries the same weight) predict. What
\Cref{thm:pernode} adds is not a different number on \emph{this} architecture, but scope: it
guarantees the same $2\times$ limit on a Transformer with heterogeneous layer widths, a case
\Cref{thm:aggregate} alone would leave open anywhere between $1$ and unbounded, and a case the
non-uniform checks above validate directly. \textbf{An exhaustive sweep of this kind cannot exceed
roughly $2\times$ against a naive-hook baseline, at any scale and for any cost-by-depth profile
short of a single dominating layer} -- not a threshold this mechanism happened to miss twice, but
one it cannot cross by construction, on any architecture a real Transformer sweep would present.

\begin{figure}[H]
\centering
\includegraphics[width=0.98\textwidth]{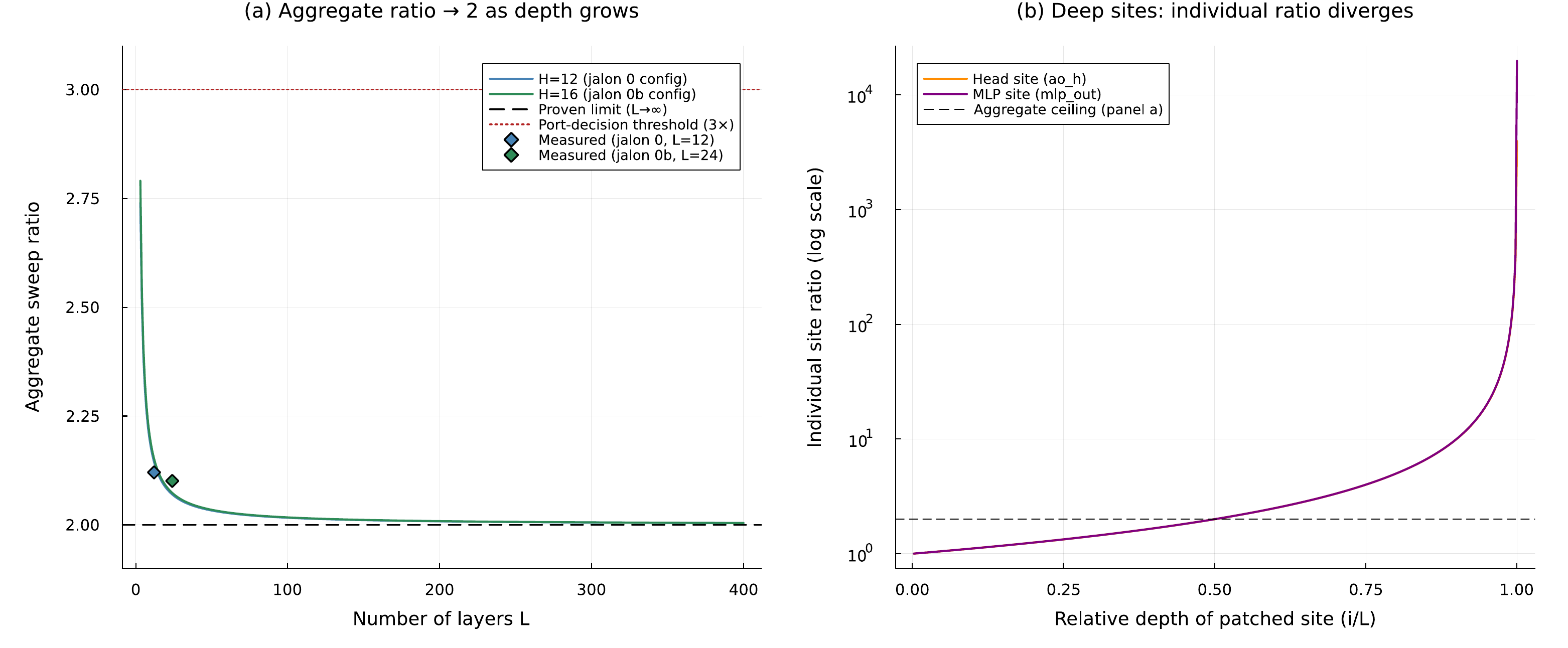}
\caption{(a) Aggregate sweep ratio vs.\ depth (exact formula, derived in \cite{costaccounting}),
with the two measured GPT-2-scale configurations overlaid: both converge toward the universal
limit of $2$ proved in \Cref{thm:pernode}, both far short of the $3\times$ port-decision threshold.
(b) The same closed form evaluated per site ($L=400$, $H=12$): the individual ratio grows without
bound as relative depth $\to 1$ -- the regime AtP*'s own top-$k$ verification step already
targets.}
\label{fig:ceiling}
\end{figure}

\paragraph{Where the mechanism helps.} \Cref{fig:ceiling}(b) confirms \Cref{rem:design}'s
individual-ratio remark: unlike the aggregate ratio, the per-site ratio grows without bound as
relative depth approaches $1$ -- exactly the shallowest-cost/deepest-benefit crossover measured in
\S\ref{sec:p4}, and exactly the workflow AtP* itself recommends: rank every site cheaply, then
verify only the top-$k$ exactly. \textsc{NeuroDSL} is not positioned to replace an exhaustive
ACDC-style sweep with something $3\times$ cheaper; it is positioned to make the exact-verification
half of AtP*'s own recommended pipeline nearly free, in exactly the depth regime that pipeline
already prefers.

\subsection{Confirmation at GPU Scale}
\label{sec:gpuscale}

Every result above runs on CPU, on an 8-layer, dim-128 model. Recomputation cost depends on graph
structure, not weight values, so correctness transfers trivially to any scale -- but the
\emph{relative size} of the amortization gain is a question of hardware cost structure. We scale the
Llama-style model to 16 layers, hidden dimension 2048, 16 heads ($\sim$0.81B parameters) on an
NVIDIA RTX A5500 Laptop GPU (17.2~GB VRAM), with no changes to the patching mechanism -- every
mechanism above is already backend-agnostic. Invariants 1--3 (\S\ref{sec:correctness}) are re-run
first and hold exactly on GPU, confirming correctness does not depend on scale or device.

\subsubsection{Two Confounds, Found and Removed}
\label{sec:consumersindex}

Per-layer cost still decreases with depth, but individual measurements are far noisier than on
CPU (run-to-run ranges of $3$--$6\times$, against a few percent on CPU). Querying the GPU's own
monitoring interface during an active benchmark identifies the cause: the GPU runs at
$705$--$795$~MHz against a rated boost of $2100$~MHz, in a low power state rather than its full
boost state, while drawing under half its power budget -- not thermal throttling ($60$--$61^\circ$C,
well under any limit), but the driver's own power-management heuristic declining to boost clocks
for a workload of many brief, bursty kernel launches. This is a genuine hardware/driver
characteristic, not a correctness problem, but a fluctuating clock confounds any comparison
between restoration strategies whose kernel-launch patterns differ. With the machine owner's
explicit permission, we lock the core clock to a fixed, moderate $1402$~MHz; this does not disable
hardware thermal protection, and observed temperature under sustained load stays at
$57$--$62^\circ$C. Locking the clock shrinks run-to-run ranges from $3$--$6\times$ to
$1.1$--$1.5\times$, matching CPU-level stability.

A second, independent bottleneck was found by profiling the restoration path itself: cache-replay
restoration loops over the cone one node at a time, and at this scale each per-node copy costs
$\sim\!0.011$--$0.016$~ms regardless of tensor size -- the fixed cost of \emph{submitting} an
operation to the driver under WDDM, not data volume. A batched variant (new) removes the redundant
launches with a single custom kernel assigning one CUDA block per node, restoring an entire cone in
one launch; verified byte-identical to the unbatched version before any speed claim, it reduces
layer-1 restoration from $20.5$~ms to $7.7$~ms in isolation, a $2.7\times$ speedup, and remains
opt-in (the unbatched version stays the default everywhere).

Separately, a follow-up investigation into CPU-side bookkeeping found that the downstream
invalidation traversal (\S\ref{sec:patchnode}) scans \emph{every rule in the namespace} to find a
node's consumers, once per node visited -- an $\mathcal{O}(|\text{cone}|\times|\text{rules}|)$
cost, not the $\mathcal{O}(|\text{cone}|+|\text{edges}|)$ the impact-subgraph bound assumes:
measured in isolation on a $9217$-node, $6912$-rule synthetic graph, a single patch call on a
$28$-node cone cost $2.373$~ms of pure bookkeeping before any recomputation. A cached
symbol-to-consumers index (new) replaces the repeated scan with a lookup table, verified against
the full $169$-test suite and a $300$-operation randomized replay producing byte-identical graph
state; this reduces the isolated $2.373$~ms cost to $0.0056$~ms, a $423\times$ reduction, with no
growth across the range tested ($73$ to $9217$ nodes). Because every GPU measurement in this
section calls the patch primitive at least once per site, this bookkeeping cost was folded into
every number measured before this fix, undiagnosed.

\subsubsection{The Amortization Gain, Measured Under Controlled Conditions}

\Cref{tab:gpusweep} compares the three restoration strategies across two independent launches,
clock locked, consumers-index fix in place, each a median over 20 runs.

\begin{table}[H]
\centering
\caption{Total cost of a full 16-site sweep at GPU scale ($\sim$0.81B parameters), clock locked to
$1402$~MHz, by restoration strategy, two independent launches (median over 20 runs each), with
the consumers-index fix in place.}
\label{tab:gpusweep}
\begin{tabular}{l c c}
\toprule
\textbf{Restoration strategy} & \textbf{Launch 1 (ms)} & \textbf{Launch 2 (ms)} \\
\midrule
Recomputation (patch, then re-evaluate) & 1122.9 & 1114.2 \\
\rowcolor{rowgray}
Cache replay & 833.2 & 818.0 \\
Cache replay, batched & \textbf{706.1} & \textbf{681.2} \\
\bottomrule
\end{tabular}
\end{table}

The two launches agree closely: $25.8\%$/$26.6\%$ gain for the existing mechanism, $37.1\%$/$38.9\%$
for the batched one -- both substantially higher than the $18.1$--$20.7\%$/$31.7$--$32.2\%$ this
same protocol measured before the consumers-index fix, since that bookkeeping cost inflated the
recomputation baseline (two patch calls per site) more than either restoration
strategy (one call per site). The batched kernel now recovers $37$--$39\%$ of the recomputation
cost, \emph{exceeding} the $36.1\%$ measured on CPU (\Cref{tab:sweep}), reversing rather than
merely narrowing the shortfall an earlier pass of this investigation had found.

\subsubsection{The Roofline Argument, Retracted}
\label{sec:roofline}

That earlier shortfall ($18$--$21\%$/$31$--$32\%$ against $36.1\%$) was originally explained by a
roofline-style argument \cite{roofline}: recomputing a cone is compute-bound, while restoring from
cache is memory- or launch-bound, and a GPU's much higher FLOP-per-byte machine balance should
make memory-bound restoration relatively more expensive on GPU than on CPU. That argument was
internally coherent, but other things were not equal: the invalidation-bookkeeping cost above was
paid on both sides of the comparison, but disproportionately inflated the recomputation baseline.
Removing that confound does not merely shrink the shortfall -- it reverses it, to a gain
\emph{above} the CPU figure. This is worth stating plainly rather than quietly editing away: the
shortfall the roofline argument was built to explain was substantially, perhaps entirely, an
artifact of an unrelated engineering bug, not a hardware-level effect. A purely theoretical
rebuttal would not have found this; only further engineering work on the mechanism itself did. The
argument's separate, still-live prediction -- that gain should rise with model width $d$, since
recomputation scales as $\mathcal{O}(d^2)$ against restoration's $\mathcal{O}(d)$ -- concerns a
trend across scale rather than the absolute gap just retracted, and is tested next.

\subsubsection{Testing the Prediction Across Scale}
\label{sec:multiscale}

We repeat \Cref{tab:gpusweep}'s measurement at two further widths, keeping head dimension and the
hidden/model ratio fixed: a much smaller model ($\sim$0.05B parameters) and a larger one
($\sim$1.82B, the largest this GPU's 17.2~GB comfortably supports with two full activation caches
held in memory), correctness invariants re-verified at each before any timing number.

\begin{table}[H]
\centering
\caption{Amortization gain vs.\ model width, three scales, clock locked to $1402$~MHz, two
independent launches each (range shown; $\sim$0.81B row reproduced from \Cref{tab:gpusweep}),
consumers-index fix in place.}
\label{tab:multiscale}
\begin{tabular}{l c c}
\toprule
\textbf{Scale (parameters)} & \textbf{Naive gain} & \textbf{Batched gain} \\
\midrule
$\sim$0.05B (dim 512) & $18.5$--$26.9\%$ & $36.3$--$40.3\%$ \\
\rowcolor{rowgray}
$\sim$0.81B (dim 2048) & $25.8$--$26.6\%$ & $37.1$--$38.9\%$ \\
$\sim$1.82B (dim 3072) & $30.4$--$31.5\%$ & $\mathbf{43.6}$--$\mathbf{45.7\%}$ \\
\bottomrule
\end{tabular}
\end{table}

With the confound removed, naive restoration now rises cleanly across all three widths
($\sim$22.7\%, $\sim$26.2\%, $\sim$31.0\% midpoints), matching the roofline prediction's direction
without exception -- a materially cleaner fit than the pre-fix data, which had shown a spurious dip
at the middle scale that this section's diagnosis attributes to the same confound expressing itself
differently across configurations. The batched kernel's gain exceeds the $36.1\%$ CPU figure at
every one of the three widths, with the margin growing at the largest width tested. (Reaching the
largest point required one further fix in the same spirit: an initial run exhausted the GPU's
available VRAM mid-sweep, producing a $7\times$ timing range and an implausible ordering;
garbage-collecting after every repetition rather than every fifth resolved it.) The tested range
remains modest (a factor of $\sim$36 between smallest and largest model), too narrow on this
hardware to see whether the trend saturates further.

\paragraph{What this section establishes.} Correctness is scale-invariant at all three widths, as
the mechanism's device-agnostic design predicts. The amortization gain is not, but its departure
from the CPU figure reversed twice over this investigation, both reversals traced to a confound
rather than to anything specific to GPU hardware. Two independently \emph{agreeing} measurements
were not sufficient evidence against a variable that could bias every run the same way, and a
theoretically coherent explanation was not sufficient evidence that the measurement it explained
was clean -- the same discipline \S\ref{sec:correctness} applies to software invariants, extended
here to hardware-dependent performance claims.

\subsection{Validating Circuit Discovery on the Induction Task}
\label{sec:induction}

Everything above demonstrates the mechanism is fast and correct on a randomly-initialized model --
a valid systems benchmark, since recomputation cost depends only on graph structure, but one that
establishes nothing about whether the search finds anything meaningful when there is something to
find. We train the same architecture on the induction task \cite{induction} (a random prefix of
length $P$, repeated once; predicting the second half's continuation is solvable only by copying
from the earlier occurrence) and ask whether the search, unmodified, recovers its documented
circuit. We add a token-embedding layer (new, wired on an existing low-level op) and train with the
AdamW primitives already in the codebase (3 layers, hidden dimension 64, 4 heads, vocabulary 20,
prefix length 8), resampling a fresh prefix every step.

On 100 held-out sequences: $100.0\%$ next-token accuracy on the repeated half versus $16.4\%$ on
the unpredictable first half (chance $5\%$) -- the signature of a learned algorithm, verified
before any causal analysis. We corrupt the token the induction mechanism must copy from
($i_{\text{src}}$) and probe the prediction at the position that must copy it ($j$), slicing
the recovery metric to row $j$ so generic downstream drift does not mix with the
induction-specific effect. Patching the \emph{source} position recovers almost nothing at any
layer ($\le 0.001$), while patching the \emph{target} position recovers $98.5\%$ already at layer 1
(\Cref{tab:induction-layers}) -- the corrected information only becomes causally load-bearing once
attention has moved it to where it is read.

\begin{table}[H]
\centering
\caption{Layer-level recovery under the induction task, source-position vs.\ target-position
patching.}
\label{tab:induction-layers}
\begin{tabular}{c c c}
\toprule
\textbf{Layer} & \textbf{Recovery (patch source $i_{\text{src}}$)} & \textbf{Recovery (patch target $j$)} \\
\midrule
1 & $+0.0005$ & $0.9854$ \\
\rowcolor{rowgray}
2 & $+0.0010$ & $0.9951$ \\
3 & $+0.0000$ & $1.0000$ \\
\bottomrule
\end{tabular}
\end{table}

The greedy search, unmodified except for the row-sliced recovery above, searches all 12 heads (3
layers $\times$ 4) with no positional hint. \Cref{tab:induction-greedy} shows two layer-1 heads
already reaching $99.6\%$ cumulative recovery; three more bring it to $99.94\%$, matching an
independent joint-patch recomputation exactly (Invariant 5).

\begin{table}[H]
\centering
\caption{Greedy search trajectory on the trained induction model, 12 candidate heads (3 layers).}
\label{tab:induction-greedy}
\begin{tabular}{c l c}
\toprule
\textbf{Step} & \textbf{Site added} & \textbf{Cumulative recovery} \\
\midrule
1 & Layer 1, Head 4 & 0.6499 \\
\rowcolor{rowgray}
2 & Layer 1, Head 2 & 0.9961 \\
3 & Layer 1, Head 3 & 0.9987 \\
\rowcolor{rowgray}
4 & Layer 1, Head 1 & 0.9992 \\
5 & Layer 2, Head 1 & 0.9994 \\
\bottomrule
\end{tabular}
\end{table}

\subsubsection{Independent Confirmation and Backward Pruning}
\label{sec:backwardprune}

As a check entirely independent of the recovery metric, we inspect each selected head's
post-softmax attention at query position $j$: the two heads found first, jointly responsible for
$99.6\%$ of the recovered effect, attend $99.8\%$ and $100.0\%$ of their weight directly to
$i_{\text{src}}$ -- the textbook induction-head signature \cite{induction}, confirmed by a
measurement the causal search never examined.

The search only ever adds sites; it never asks whether one has become redundant once the others
are present. One of the five selected sites (Layer 1, Head 1) does not attend to the source
position at all, hinting that its retention may reflect a small residual gain rather than genuine
participation. A backward-pruning pass (new) tests this directly, but cannot simply undo a site
in place: three of the five selected sites lie strictly upstream of the fifth via the residual
stream, so removing an upstream site while a downstream one remains active would silently
invalidate and discard the downstream patch at the next \texttt{demand!} call. Instead, each
candidate subset is tested by resetting the full union of all five sites' cones to the corrupted
baseline (cache-replay restoration, exact per Invariant 3) and reapplying only that subset in its
original order -- always topologically safe, since layer-1 sites already precede the layer-2 site
in the search's own order. Applied here, it removes Layer 2, Head 1 -- the last-added, only
layer-2 site -- with no measurable loss (sliced-row recovery $0.9994 \to 0.9992$; full-output
recovery $0.9913 \to 0.9919$), consistent with its own attention weight on $i_{\text{src}}$
($0.121$) sitting an order of magnitude below the two dominant layer-1 heads ($0.998$--$1.0$). The
four remaining layer-1 heads alone constitute the circuit's minimal causal core.

\subsection{Extending the Mechanism to Structural Surgery}
\label{sec:surgery}

Everything above treats the graph's structure as fixed. The same persistence that makes a patch
cheap -- individually addressable nodes, explicit validity state -- also makes \emph{mutating}
structure mid-training cheap, inheriting the same cone bound rather than requiring a rebuild from
scratch. A structural-mutation primitive inserts a new transformer block after a chosen
residual-stream node, zero-initializing its output projections so the graft computes the identity
function exactly at insertion -- verified bit-for-bit on a real trained model. A second
construction offers a gated variant: a learnable scalar gate multiplying the branch's output, with
the branch's own weights left randomly initialized (a ReZero-style variant).

\subsubsection{A Grafted Layer Earns Its Capacity}
\label{sec:hotsurgery}

We insert a fifth layer into a 4-layer character-level language model mid-training, after
$10{,}000$ steps on TinyShakespeare, and continue both the grafted model and a fresh 4-layer
control for the same total budget ($40{,}000$ steps) -- a fairer test than grafted-vs-itself, since
it asks whether the added capacity is worth its share of the \emph{same} compute.

\begin{figure}[H]
\centering
\includegraphics[width=0.85\textwidth]{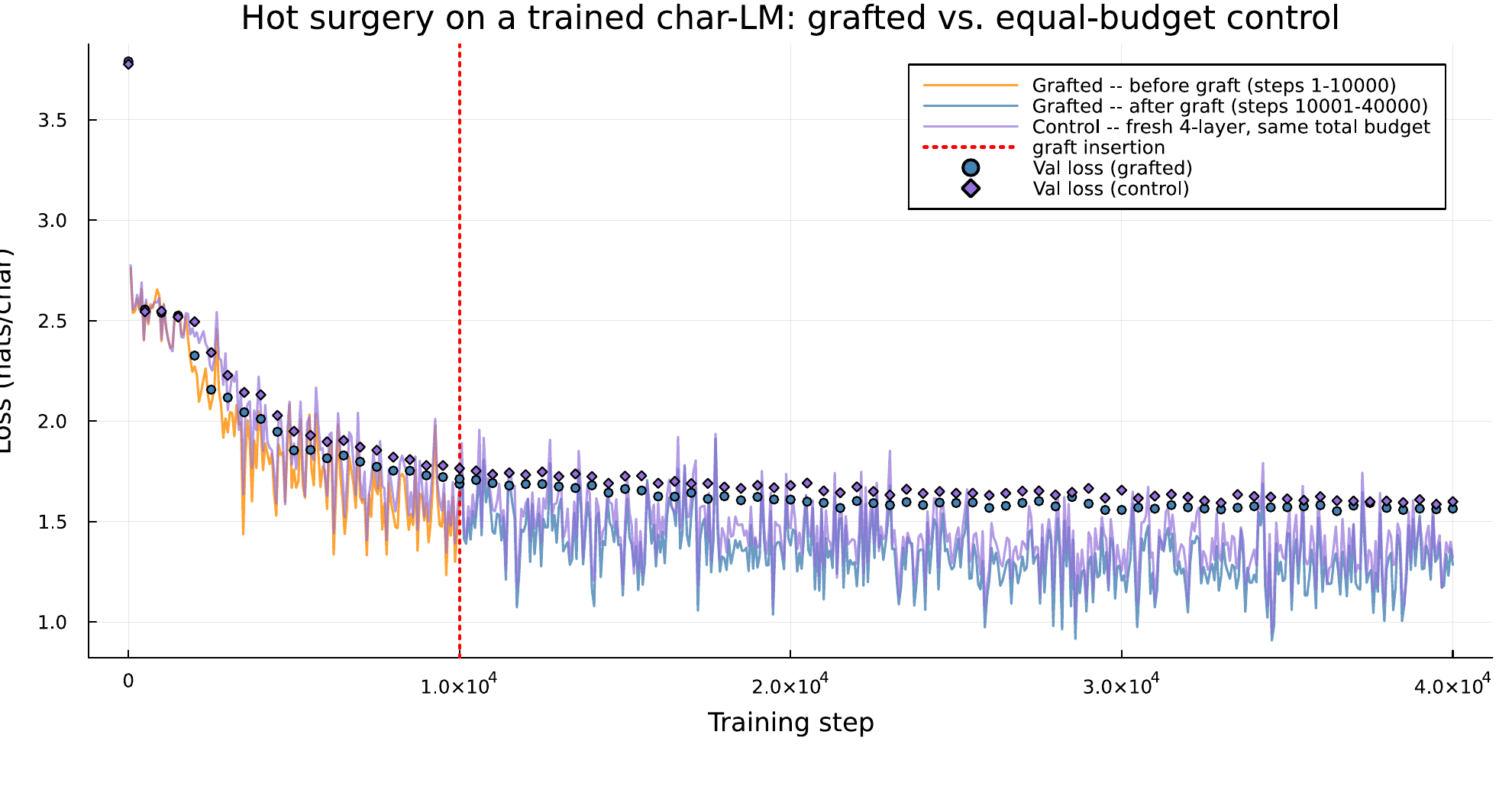}
\caption{Grafted model (orange before, blue after insertion at step $10{,}000$) vs.\ a fresh
4-layer control trained for the same total budget. The graft's validation loss ends lower despite
starting from a smaller model.}
\label{fig:hotsurgery}
\end{figure}

The grafted model reaches a lower final validation loss than the control ($1.5647$ vs.\ $1.5995$
nats/char) at identical total step count. This is a single run with no seed variation tested;
\S\ref{sec:goulot} immediately below runs a closely related grafting comparison over three seeds
and finds that a comparison of exactly this kind can invert sign on one of three seeds, so the
result above should be read as an observation, not a settled comparison. A greedy circuit search
(\S\ref{sec:search}) over six
frozen test windows -- selected to avoid a ceiling effect an earlier attempt hit, where windows
already near-saturated at $0.95$--$1.0$ recovery left nothing for added capacity to explain -- finds
the grafted layer recruited into the retained circuit on one of six windows, with its per-head
sweep on the rest indistinguishable from noise below a pre-registered threshold. The graft's
weights leave the identity manifold with substantial, smoothly growing norms, so the added
capacity is not dormant: it earns the loss improvement above without acquiring an individually
detectable role in this specific circuit.

\subsubsection{Does Causal Diagnosis Direct Beneficial Placement? A Negative Result}
\label{sec:goulot}

The natural next question is whether a causal diagnosis can \emph{direct} where new capacity
should be grafted, not merely describe the network afterward. We test this directly. A synthetic
$N$-hop associative-recall task is built (randomized-order key-value chain; the correct answer
requires traversing the whole chain, so a single-hop induction head answers wrong) specifically
because the induction task above saturates too fast for this purpose (full-circuit recovery never
dropped below $0.85$ across a wide screen of candidate windows). On a 6-layer model trained on the
3-hop variant, per-layer patch recovery varies genuinely across depth-matched layers 2--6
($0.13$--$0.26$, non-monotone with depth, excluding layer 1's pure proximity artifact); layer 3
(recovery $0.26$) is designated the \emph{bottleneck}, layer 2 (recovery $0.13$) the depth-matched
\emph{control}.

We graft the gated construction after each site, same random seed for both initial weights
and batch order, so placement is the only difference between arms. Three criteria are
pre-registered before training, checked after $9{,}000$ steps over three seeds: (i) the
bottleneck-placed graft's gate should exceed the control-placed graft's by more than $2\times$,
stably across seeds; (ii) the bottleneck graft should rank in the top three sites of a post-hoc
circuit search, the control outside the top ten; (iii) the bottleneck-placed graft should reach
lower loss than the control-placed graft at equal budget.

\begin{figure}[H]
\centering
\includegraphics[width=0.85\textwidth]{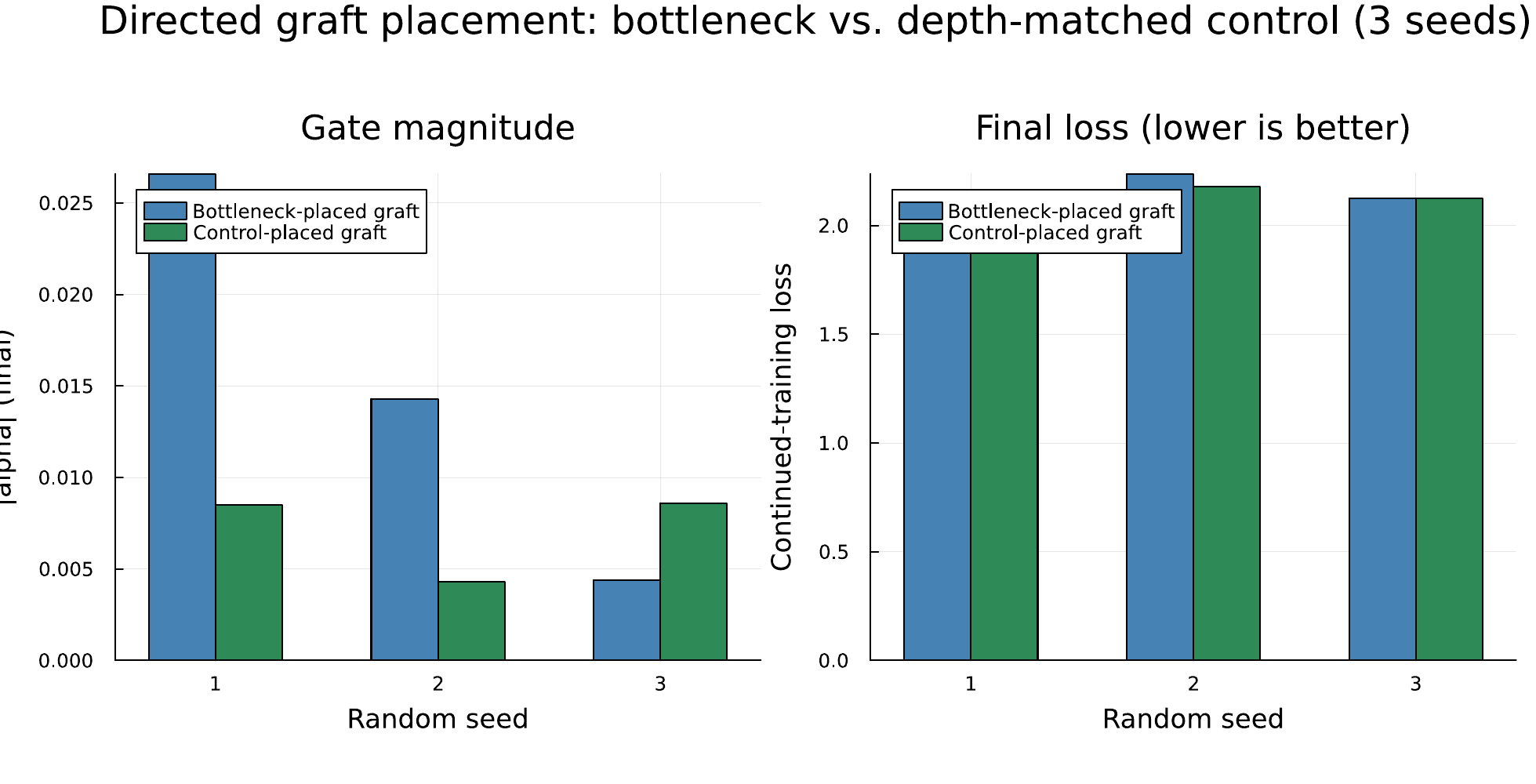}
\caption{Bottleneck- vs.\ control-placed graft, three seeds. Neither gate magnitude nor final loss
favours the bottleneck placement consistently.}
\label{fig:goulot}
\end{figure}

All three criteria fail. (i) holds on two of three seeds but inverts on the third ($0.0086$ vs.\
$0.0044$, control larger). (ii) fails on every one of six runs: the graft never appears in the top
three at either placement, on any seed -- the same layer-1 heads are recovered regardless of where
it sits. (iii) fails outright: the control-placed graft reaches \emph{lower} loss on two of three
seeds ($2.0590$ vs.\ $2.1053$; $2.1779$ vs.\ $2.2382$), the opposite of the hypothesis. We report
this as a genuine negative result on this specific setup -- this task, this depth, this gate
mechanism, nine thousand steps -- not evidence that causal diagnosis is never actionable for
placement. What \S\ref{sec:hotsurgery}--\S\ref{sec:goulot} together establish is that the
persistent graph makes the full diagnose-graft-rediagnose cycle cheap enough to test this question
empirically, in minutes, rather than leaving it unasked.

\section{Discussion and Limitations}
\label{sec:discussion}

\paragraph{From a proven ceiling to a testable claim.} \Cref{thm:pernode} rules out exhaustive
sweep coverage as a route to closing the ACDC/AtP* fidelity-cost gap at any scale or cost-by-depth
profile, and identifies exactly where the mechanism does help instead: verifying a small number of
deep, late-ranked candidates, the second half of AtP*'s own recommended workflow. This paper does
not yet run that workflow end to end -- ranking candidates with an AtP-style backward pass, then
verifying only the top-$k$ with the sweep procedure -- on a task with a documented
ground-truth circuit; \Cref{sec:induction} shows the search machinery finds such a circuit
unassisted, and combining that with an AtP-style pre-ranking step is the natural next empirical
step.

\paragraph{Scale and task grounding, not yet combined.} The 8-layer, dim-128 CPU model used in
\S\ref{sec:costdepth}--\S\ref{sec:ceilingexp} isolates the systems mechanism at low iteration cost;
\Cref{sec:induction} grounds correctness on a real task but stays small and CPU-only, without
re-benchmarking the amortized sweep there; \Cref{sec:gpuscale} grounds scale but uses random
weights, with no circuit to discover; \Cref{sec:surgery} grounds task on a real trained model but
stays small and does not re-benchmark the sweep either. Automated circuit search, amortized for
speed, at GPU scale, on a real trained language model with a documented circuit -- combining all
three dimensions this paper tests only pairwise -- remains the natural next step, on a bigger
model or a more complex circuit such as IOI.

\paragraph{Limitations.} The GPU-scale trend (\Cref{tab:multiscale}) spans a factor of only
$\sim$36 between smallest and largest model tested, too narrow on this hardware to see whether it
saturates at larger scale. Backward pruning is run once, after the search completes;
whether interleaving pruning with addition changes the trajectory is unexplored, since the
two-pass version already answers the necessity question this paper asks. \S\ref{sec:goulot}'s
negative result is specific to one task, depth, and gate mechanism, and should not be read more
broadly than that. \S\ref{sec:hotsurgery}'s hot-surgery comparison is a single run with no seed
variation, unlike \S\ref{sec:goulot}'s test immediately following it, which found that exactly this
kind of comparison can be seed-sensitive on a closely related task; the loss figures reported there
should be read as a single-run observation, not a robust effect size.

\section{Conclusion}
\label{sec:conclusion}

A causal-tracing sweep is not one patch but many, run against a shared corrupted baseline. Because
a single patch's cost is a purely structural quantity, we asked -- and answered with a theorem,
before any implementation -- whether an exhaustive, per-node sweep's aggregate cost converges to a
ceiling as depth grows: bounded by an exact pair-counting identity holding at every finite depth,
for \emph{every} cost-by-depth profile, with no asymptotic hypothesis, it does -- converging to
\emph{exactly} $2\times$ whenever no single layer asymptotically dominates the network's cost
(\Cref{thm:pernode}) -- strengthening a companion study's depth-uniform-only result
\cite{costaccounting}, and identifying that same hypothesis's failure (a single dominating layer)
as what raises the ratio instead to an exactly computable $8/3$ (\Cref{rem:atom}). This closes off, on
strictly more general grounds than a depth-uniform architecture alone, a real methodological hope:
that \textsc{NeuroDSL}'s per-site locality might let an exhaustive, ACDC-style sweep scale into a
genuine alternative to fast-but-approximate attribution such as AtP*. It cannot, at any scale or
profile short of a single dominating layer -- but the same closed form shows the mechanism instead
makes AtP*'s own recommended top-$k$ exact-verification step, applied to deep and late candidates,
nearly free.

We confirmed both halves of this claim empirically. Cache-replay restoration and the sweep
procedure realize the saving in practice by recognizing that a sweep's
restoration step need not be computed at all, since the corrupted baseline is already known,
removing $36.1\%$ of total sweep cost on an 8-layer CPU model, verified correct by exact-equality
invariants before any timing number. At $\sim$0.81--1.82-billion-parameter GPU scale, reaching a
trustworthy number required diagnosing and removing two independent confounds -- an unlocked GPU
clock and an $\mathcal{O}(|\text{cone}|\times|\text{rules}|)$ invalidation-bookkeeping cost -- and
we report plainly that doing so reversed, rather than merely revised, a roofline-style explanation
we had initially offered for the shortfall it left uncorrected: a theoretically coherent
explanation for a measurement is not evidence the measurement itself was clean. Cross-validated
against a real PyTorch run on identical, exported weights, the single-patch advantage is the
depth-dependent crossover the theorem's per-site analysis predicts, trailing at the shallowest
site and reaching $10\times$ at the deepest.

Trained on the induction task, the same unmodified search finds the right answer, not just a fast
one -- a small set of attention heads reaching $99.94\%$ of the causal effect, independently
confirmed by their attention patterns and reduced by backward pruning to a four-head minimal core.
Extending the same persistence from patching values to mutating structure, a layer grafted into a
real trained model outperforms a fresh, equal-budget control, while three pre-registered criteria
for letting causal diagnosis \emph{direct} such a graft's placement all fail -- a negative result
we report as such, because the persistent graph's real contribution here is making the question
cheap enough to ask empirically, in minutes, rather than settling for an untested assumption in
either direction. A companion paper reports a third use of the same exact-graft primitive --
scheduling growth events during training -- separately, since it shares only the mechanism with
this paper, not its method or audience.

\textsc{NeuroDSL} is open-source at \url{https://github.com/nevermind78/NeuroDSL}.


\end{document}